\PassOptionsToPackage{hyphens}{url}
\PassOptionsToPackage{most}{tcolorbox}
\PassOptionsToPackage{numbers,sort&compress}{natbib}
\documentclass[11pt]{article}

\let\standardaddcontentsline\addcontentsline
\usepackage[preprint]{arxiv}
\let\addcontentsline\standardaddcontentsline
\usepackage{times}
\usepackage[T1]{fontenc}
\usepackage{graphicx}
\usepackage{microtype}
\usepackage{amsmath,amssymb}
\usepackage{booktabs}
\usepackage{algorithm}
\usepackage{algorithmic}
\usepackage{placeins}
\usepackage{xurl}
\usepackage{tabularx}
\hypersetup{
  pdftitle={SpecGround: Agentic Visual Grounding via Dual-Graph Reasoning and Spectral Candidate Modeling},
  pdfauthor={Chujie Wang, Can Ran, Ruiqi Liu, Yuxiang Ruan, Yuhao Pan, Longjun Lu, Chenfei Wu, Xi Chen, Chu He}
}

\newcommand{\correspondenceemail}{chujie@whu.edu.cn}
\newcommand*{\projectpageurl}{https://chujie-wang.github.io/SpecGround/}
\newcommand{\abstractcontacts}{\par\medskip
  \noindent{\small
    \let\projectpagelink\empty
    \ifx\projectpageurl\empty\else
      \def\projectpagelink{\expandafter\url\expandafter{\projectpageurl}}\fi
    \begin{tabularx}{\linewidth}{@{}l@{\qquad}X@{}}
      \textbf{Contact:} &
      \href{mailto:\correspondenceemail}{\texttt{\correspondenceemail}} \\
      \textbf{Project Page:} & \projectpagelink
    \end{tabularx}}\par
}

\title{SpecGround: Agentic Visual Grounding via Dual-Graph Reasoning and Spectral Candidate Modeling}

\author{
\normalfont
Chujie Wang$^{1,*}$ \quad Can Ran$^{1,*}$ \quad Ruiqi Liu$^{2}$ \quad
Yuxiang Ruan$^{1}$ \quad Yuhao Pan$^{3}$\\
\normalfont
Longjun Lu$^{1}$ \quad Chenfei Wu$^{1}$ \quad Xi Chen$^{1,\dagger}$ \quad Chu He$^{1,\dagger}$\\[4pt]
\normalfont\small
$^{1}$Wuhan University \quad $^{2}$University of Toronto\\
\normalfont\small
$^{3}$The Hong Kong University of Science and Technology\\[2pt]
\normalfont\small
$^{*}$Equal contribution. \quad $^{\dagger}$Corresponding authors.
}

\begin{document}
\fancypagestyle{firstpage}{
  \fancyhf{}
  \rhead{\small\textcolor[HTML]{4D4D4D}{\today\quad Preprint}}
  \cfoot{\thepage}
  \renewcommand{\headrulewidth}{0.4pt}
}
\maketitle
\vspace{-5mm}
\begin{abstract}
Referring expression comprehension is a core task in visual grounding. Most existing methods map an image-expression pair to a bounding box in a single pass. They rely on extensive task-specific training to encode compositional constraints into model parameters. This design provides little control over intermediate reasoning and offers no explicit mechanism for error recovery. We present SpecGround, a training-free framework that turns visual grounding into a multi-step reasoning process with persistent candidate states. SpecGround builds a directed scene graph to represent object relations and a candidate affinity graph to capture the structure of competing candidates. Its spectral candidate model analyzes the normalized graph Laplacian to measure candidate separation and ambiguity. These spectral signals guide verification, additional perception, and recovery. Explicit reasoning operators then filter and select the final target. SpecGround can work with different open-vocabulary detectors without updating their parameters. Experiments on RefCOCO, RefCOCO+, and RefCOCOg show consistent performance gains across multiple detectors. SpecGround also exposes its candidate states and decision steps, making the grounding process transparent and easy to inspect.
\abstractcontacts
\end{abstract}

\begin{figure}[t]
\centering
\includegraphics[width=0.63\linewidth]{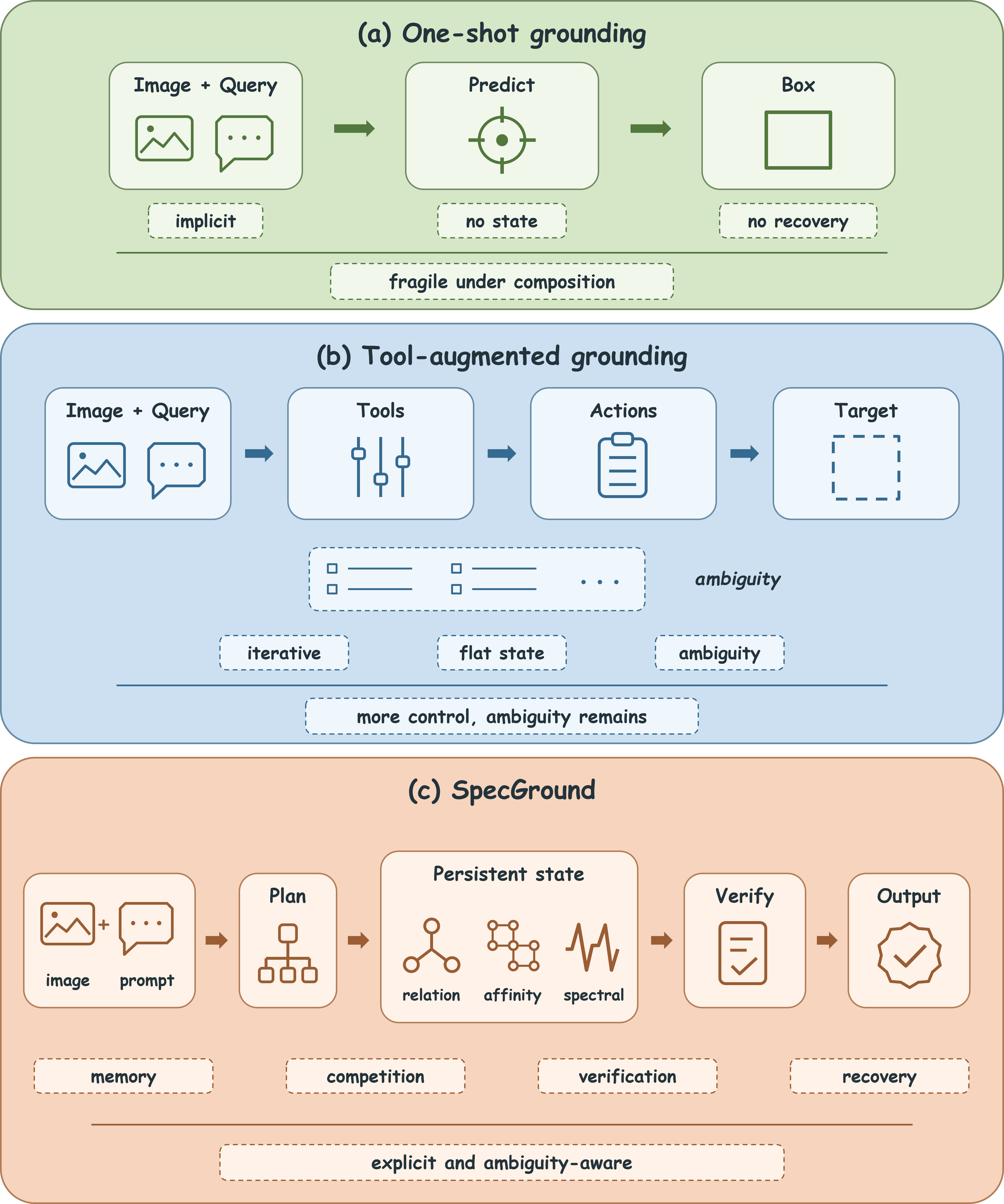}
\caption{Grounding paradigms. One-shot prediction and flat-state tool use leave compositional ambiguity implicit. SpecGround maintains relation, affinity, and spectral state for verified recovery and selection.}
\label{fig:teaser}
\end{figure}

\section{Introduction}
\label{sec:intro}

Referring expression comprehension (REC) localizes the object described by a natural-language expression. Most systems learn a direct mapping from an image--expression pair to one box. This formulation is effective when the referent is visually distinctive, but it becomes fragile when the expression combines attributes, relations, and ordinal constraints or when several objects share the same appearance. All constraints must then be resolved inside one hidden computation, and an early mistake cannot be inspected or repaired.

The difficulty is not only recognizing the target category. A grounding system must also answer three different questions: whether the correct object has been proposed, how each proposal relates to reference objects, and whether the remaining candidates are sufficiently separated to justify a final decision. A flat candidate list mixes these uncertainties together. It also discards useful intermediate evidence after each perception call, making repeated detection and recovery difficult to control. A training-free solution therefore needs an explicit state that preserves object identity, separates semantic relations from candidate competition, and exposes uncertainty in a form that a compact language model can use reliably.

Language models provide open-ended semantic interpretation and action selection, whereas numerical geometry and graph updates require exact execution. SpecGround therefore assigns semantic decisions to a compact controller and routes every proposed action through a validator and deterministic executor. This boundary preserves language flexibility while making state updates reproducible.

Open-vocabulary detectors and grounded vision--language models improve category coverage, but they still return a flat proposal set or a direct prediction \cite{kamath2021mdetr,li2022glip,liu2024groundingdino,peng2023kosmos2}. Training-free methods reduce task-specific supervision through visual prompting or frozen-model composition \cite{subramanian2022reclip,shtedritski2023redcircle,shen2023groundvlp}. Agentic approaches add iterative reasoning \cite{luo2025groundingagent}, yet their intermediate state is commonly textual or list-based, leaving query-conditioned relations and candidate competition implicit.

We present SpecGround, a training-free framework that casts visual grounding as a bounded sequence of validated state transitions (Fig.~\ref{fig:teaser}). A frozen Qwen controller compiles the expression into executable constraints and selects high-level actions. Frozen perception tools supply observations, while deterministic operators execute geometry, set operations, ranking, and recovery. The persistent state contains two graphs with complementary roles: a directed scene-relation graph stores typed target--reference relations, and a symmetric candidate-affinity graph models competition among active target candidates. The normalized graph Laplacian converts local affinities into a global spectral description of candidate separation. This state guides verification, additional perception, recovery, and termination while preserving a replayable trace.

Our contributions are threefold:
\begin{itemize}
    \item We reformulate training-free visual grounding as persistent, multi-step inference. Language decisions are schema-constrained, while numerical graph construction and state transitions remain deterministic.
    \item We introduce a dual-graph state and spectral candidate model. The scene-relation graph represents executable semantic constraints, the candidate-affinity graph organizes proposal competition, and its Laplacian spectrum exposes global ambiguity to the verifier.
    \item We evaluate 57,457 expressions across eight RefCOCO-family splits with three frozen perception backends. SpecGround improves weighted Acc@0.5 by 1.09, 11.09, and 17.36 points for Rex-Omni, GroundingDINO-T, and YOLO-World, respectively. On GroundingDINO-T, it also outperforms a graph-density control and direct multi-round detection with Qwen.
    On RefSpatial-Expand-Bench Location, SpecGround improves Point-in-Mask accuracy for all three backends in both indoor and outdoor scenes.
\end{itemize}

\section{Related Work}
\label{sec:related}

\paragraph{Visual grounding and training-free REC.}
REC evolved from modular language--region alignment and compositional reasoning to end-to-end transformer grounding \cite{yu2018mattnet,yang2019faoa,yang2019cmatt,wang2019lgrans,hong2022language,deng2022transvg,li2021reftr,zhu2022seqtr,kamath2021mdetr}. Pseudo-Q generates training queries from unlabeled images \cite{jiang2022pseudoq}. UniTAB and OFA generate sequences that can represent both text and box coordinates \cite{yang2022unitab,wang2022ofa}. GLIP, OWL-ViT, APE, and Grounding DINO use language inputs to broaden the categories that detectors can recognize \cite{li2022glip,minderer2022owlvit,shen2024ape,liu2024groundingdino}. Grounded multimodal models add location tokens, region inputs, or entity-level decoding \cite{peng2023kosmos2,chen2023shikra,li2023covlm,zhang2024gpt4roi}. Zero-shot approaches use visual prompts \cite{yao2021cpt,shtedritski2023redcircle,yang2024fgvp}, region--text scores \cite{subramanian2022reclip}, diffusion features \cite{liu2023vgdiffzero}, or structural matching \cite{han2023relvla}. GroundVLP combines localization cues from a pretrained vision--language model with open-vocabulary detections \cite{shen2023groundvlp}. Contrastive Region Guidance ranks proposals by contrasting responses with and without region evidence \cite{wan2024crg}.

\paragraph{Agentic and structured grounding.}
GroundingAgent combines open-vocabulary proposals with iterative language reasoning without task-specific tuning \cite{luo2025groundingagent}. It describes candidate regions and uses those descriptions and spatial cues to assess how well each candidate matches the expression. More general tool-using systems interleave language decisions with external execution \cite{yao2023react,schick2023toolformer,shen2023hugginggpt,yang2023mmreact,gupta2023visprog,suris2023vipergpt,subramanian2023codevqa,zeng2022socratic}. NAVER and VIRO emphasize explicit execution and verification, while Rex-Thinker and VGent separate semantic reasoning from localization \cite{huang2025naver,chen2026viro,li2025rexthinker,wang2026vgent}. Entropy-Gradient Grounding uses uncertainty to guide iterative zooming and termination \cite{gropl2026entropy}. SpecGround maintains persistent candidate IDs, typed relations, and affinity scores across rounds.

\paragraph{Graph representations.}
Scene graphs encode directed object relations \cite{krishna2017visualgenome,xu2017scenegraph,zellers2018motifs,tang2019vctree,hudson2019gqa} and support pseudo-labeling for REC \cite{wu2023scenegraphrec}. SGREC builds a query-driven scene graph with object descriptions, spatial relations, and interactions, then passes a textual representation to an LLM for target selection \cite{wu2026sgrec}. SpecGround applies query-conditioned predicates to its scene-relation graph as candidates change. A separate affinity graph supplies spectral distances for the stopping rule. Its Laplacian embedding draws on spectral graph methods for describing connectivity \cite{fiedler1973connectivity,chung1997spectral,shi2000normalized,belkin2003laplacian,coifman2006diffusion,ng2002spectral,vonluxburg2007tutorial}.

\begin{figure}[t]
\centering
\includegraphics[width=0.98\textwidth]{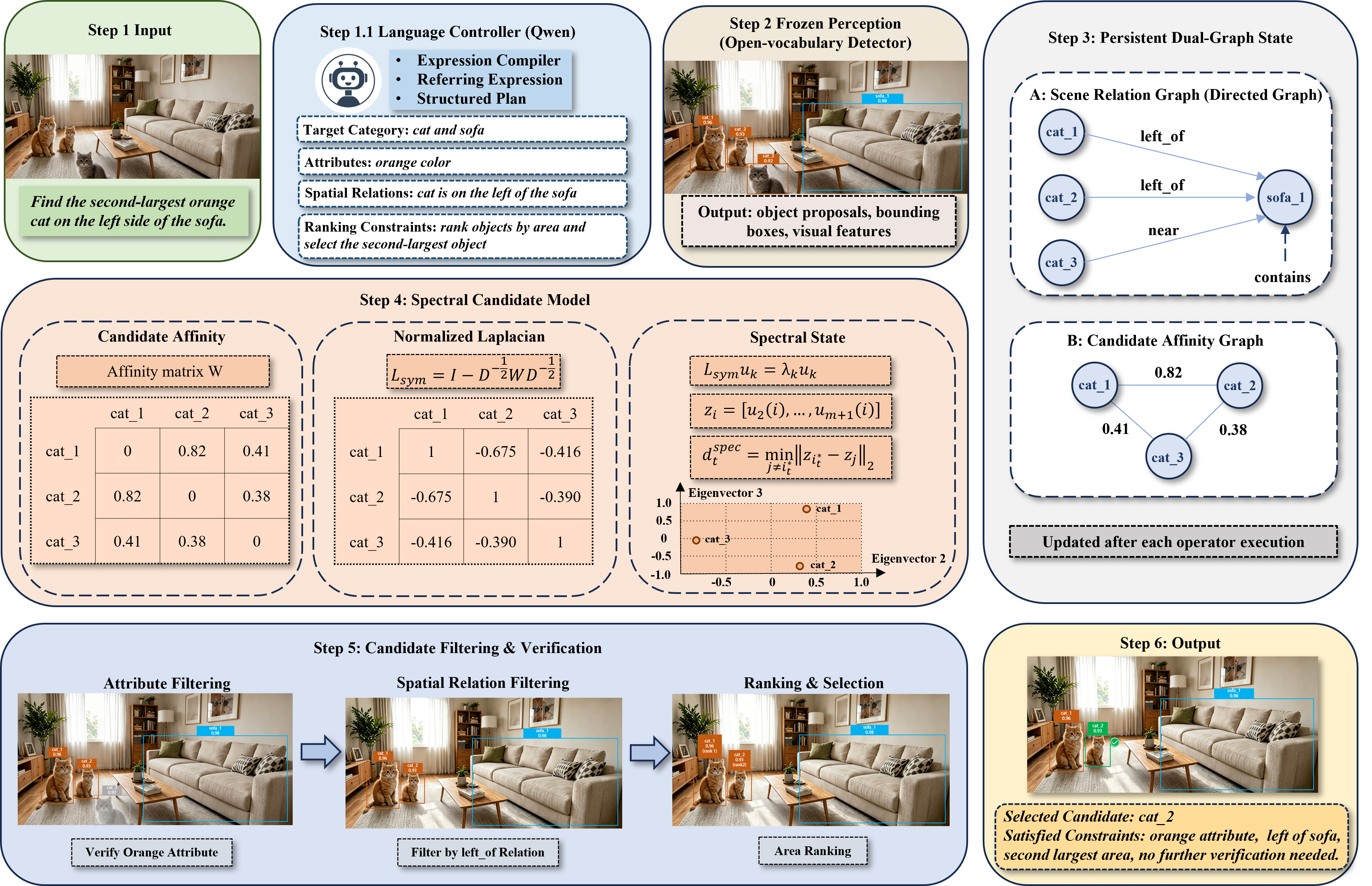}
\caption{Inference architecture of SpecGround. The frozen controller compiles the expression into structured constraints, frozen detectors populate proposal memory, and deterministic operators update the directed scene-relation graph and symmetric candidate-affinity graph. The affinity graph supplies spectral distances for verification as the active set changes.}
\label{fig:framework}
\end{figure}

\section{Method}
\label{sec:method}

\subsection{Problem Formulation and Persistent State}
Given an image $I$ and expression $q$, conventional REC predicts a box in one pass,
\begin{equation}
 b^*=\arg\max_{b\in\mathcal B(I)} s(I,q,b).
\end{equation}
SpecGround grounds the expression through a bounded sequence of validated actions. The compiler retrieves cached plans and calls Qwen to compile and cache new plans on a miss. Each plan has the form
\begin{equation}
 P=(y,\mathcal A^+,\mathcal A^-,\mathcal R,\rho,\nu),
\end{equation}
where $y$ is the target concept, $\mathcal A^+$ and $\mathcal A^-$ are positive and negative attributes, $\mathcal R$ contains typed relations to reference objects, $\rho$ is an optional ordinal or ranking rule, and $\nu$ specifies whether rejection is admissible. Each plan follows a typed schema.

At step $t$, the persistent state is
\begin{equation}
 S_t=(G_t^r,G_t^a,\mathcal C_t,\mathcal M_t,H_t,B_t),
\end{equation}
where $G_t^r$ is the directed scene-relation graph, $G_t^a$ the symmetric candidate-affinity graph, $\mathcal C_t$ the active target set, $\mathcal M_t$ named intermediate sets, $H_t$ the execution history, and $B_t$ the remaining action and tool budgets. The state summary $\phi(S_t,P)$ provides stable node IDs, evidence, unresolved constraints, recent actions, verifier feedback, and spectral statistics. Algorithm~\ref{alg:specground} verifies the bootstrap state before entering the controller loop. Each iteration follows
\begin{equation}
\begin{aligned}
 \hat a_t &= \pi_{\mathrm{LLM}}(\phi(S_t,P)), &
 a_t &= \operatorname{Validate}(\hat a_t,S_t),\\
 o_t &= \operatorname{Execute}(a_t,I,S_t), &
 S_{t+1} &= \mathcal T(S_t,a_t,o_t).
\end{aligned}
\end{equation}
We instantiate $\pi_{\mathrm{LLM}}$ with frozen Qwen3.6-35B. Its action schema covers proposal generation, attribute verification, relation filtering, ranking, set operations, crop re-detection, backtracking, stopping, and rejection. Actions refer to candidates by ID and intermediate sets by name. The executor resolves those references against $S_t$ and computes numerical updates from the stored observations. Invalid actions return structured errors and leave the state unchanged. For fixed $a_t$ and $o_t$, $\mathcal T$ is deterministic.

Every transition preserves
\begin{equation}
\begin{aligned}
\mathcal C_t &\subseteq V_t,\quad W_t=W_t^\top\geq 0,\\
B_{t+1} &\preceq B_t,\quad \operatorname{range}(\mathcal M_t)\subseteq 2^{V_t}.
\end{aligned}
\end{equation}
These invariants keep node references valid, ensure a well-defined normalized Laplacian, enforce monotone budgets, and make named sets replayable. The controller therefore handles open-ended semantics through a bounded JSON-style interface, while all numerical computation remains reproducible.

\subsection{Persistent Scene-Relation Graph}
Perception returns observations rather than final answers. Proposal memory assigns each object a stable identifier and stores its box, canonical label and aliases, phrase support, attributes, provenance, and active status. A proposal is merged with a compatible node when their overlap exceeds $\tau_{\mathrm{merge}}$; otherwise it creates a new node. Stable identities allow later actions to revisit the same object after re-detection, filtering, or recovery.

For constraint $r$, a new observation with support $\hat e_{i,r}^t$ and reliability $\omega_t$ updates evidence by
\begin{equation}
 e_{i,r}^{t+1}=1-(1-e_{i,r}^{t})(1-\omega_t\hat e_{i,r}^{t}).
\end{equation}
The noisy-OR update preserves accumulated support while incorporating each new observation without calibrating scores across perception calls. Contradictory evidence is stored separately and enters deterministic penalties. Verified categories, negation, and named relations act as hard constraints; appearance attributes remain soft until supported by an observation.

The scene-relation graph $G_t^r=(V_t,E_t^r)$ contains target, reference, and auxiliary objects. Each edge $(i,j,r,\kappa_r(i,j))$ is directed and typed. Geometric predicates such as left-of, above, near, inside, and contains are computed from normalized boxes; semantic or depth-sensitive relations require visual evidence. For target set $C$ and reference set $R$, relation filtering is
\begin{equation}
 F_r(C,R)=\{i\in C:\exists j\in R,\ \kappa_r(i,j)\geq\tau_r\}.
\end{equation}
The same deterministic interface supports intersection, union, complement within a named parent set, and ordinal ranking. Outputs are stored in $\mathcal M_t$ for reuse and rollback. A missing reference marks the relation as unresolved and keeps the current named set available for the next detection call. For ordinal queries, the executor sorts the active set by the specified attribute, stores the order, and selects the requested rank.

Figure~\ref{fig:framework} shows the execution for the second-largest orange cat to the left of the sofa. The executor filters cats by color and their relation to the sofa, then ranks the surviving boxes by area. The scene graph preserves the sofa as a reference, and the affinity graph tracks competition among the active cats as the filters narrow the set.

\subsection{Candidate-Affinity Graph}
Typed relations explain why a candidate satisfies the query, but not how the surviving candidates compete. We therefore construct $G_t^a=(\mathcal C_t,W_t)$ over active target candidates only. The graph is undirected and nonnegative, with
\begin{equation}
\begin{aligned}
 W_{ij}={}&\alpha_g k_{\mathrm{geo}}(i,j)
 +\alpha_e k_{\mathrm{evid}}(i,j)\\
 &+\alpha_p k_{\mathrm{prov}}(i,j),\qquad W_{ii}=0.
\end{aligned}
\end{equation}
The kernels compare normalized box geometry, constraint evidence, and proposal provenance. The geometric kernel adapts its bandwidth to local proposal spacing. Box overlap contributes to duplicate affinity in proportion to category and attribute compatibility. The graph uses boxes and stored evidence across all backends. Union-$k$NN retains a pair when either endpoint selects the other and averages the two directed affinities to set its weight. Edges with weight below 0.05 are pruned.

\subsection{Spectral Candidate State}
Let $n_t=|\mathcal C_t|$ and $D_{ii}=\sum_jW_{ij}$. We set $D_{ii}^{-1/2}=0$ for zero-degree nodes and define the normalized Laplacian
\begin{equation}
\begin{aligned}
L_{\mathrm{sym}} &= D^{-1/2}(D-W)D^{-1/2},\\
L_{\mathrm{sym}}u_k &= \lambda_k u_k.
\end{aligned}
\end{equation}
For positive-degree nodes, this definition is equivalent to $I-D^{-1/2}WD^{-1/2}$. Isolated nodes contribute zero rows and columns and enter the numerical nullspace. Let $q_t=|\{k:\lambda_k\leq\epsilon_0\}|$ denote the numerical nullity, with $\epsilon_0=10^{-6}$. We initially retain the first
\begin{equation}
 r_t=\min\{4,\,n_t-q_t\}
\end{equation}
positive-frequency modes after the nullspace and define
\begin{equation}
 U_t=[u_{q_t+1},\ldots,u_{q_t+r_t}],\qquad
 z_i=U_t^\top e_i.
\end{equation}
We extend $r_t$ to retain the full eigenspace at a tied cutoff. Pairwise distances $\|U_t^\top(e_i-e_j)\|_2$ are invariant to eigenvector signs and rotations within that eigenspace. The normalized Laplacian satisfies $L_{\mathrm{sym}}(cW)=L_{\mathrm{sym}}(W)$ for $c>0$, so the embedding describes relative candidate structure. An empty candidate set triggers recovery or rejection.

The controller receives a compact summary of the graph: leading positive eigenvalues, selected eigengaps, density, numerical component count, and distances among leading candidates. SpecGround recomputes the spectrum after filtering or updating proposals so verification uses the current candidates.

For $n_t$ active candidates, affinity construction costs $O(n_t^2)$ and dense eigendecomposition costs $O(n_t^3)$. We cap $n_t$ at 40 and serialize the graph statistics and competitor distances used by the controller.

\subsection{Verification, Recovery, and Termination}
A deterministic candidate score aggregates an optional detector prior, accumulated evidence, and conflict penalties:
\begin{equation}
 s_i^t=\beta_0p_i+\sum_{r\in\mathcal Q^+}\beta_r e_{i,r}^t
 -\sum_{r\in\mathcal Q^-}\beta_r e_{i,r}^t-\Omega_i^t.
\end{equation}
Here, $\mathcal Q^+$ and $\mathcal Q^-$ are the positive and negative query constraints. The detector prior has weight $\beta_0=0$ for backends without a calibrated prior. The direct prediction initializes the incumbent $i_t^*$. The semantic margin $m_t=s_{(1)}^t-s_{(2)}^t$ is the difference between the two highest candidate scores. The incumbent's nearest spectral competitor defines
\begin{equation}
 d_t^{\mathrm{spec}}=\min_{j\neq i_t^*}\lVert z_{i_t^*}-z_j\rVert_2.
\end{equation}
With one active candidate, $m_t=d_t^{\mathrm{spec}}=+\infty$. The verifier accepts the incumbent when
\begin{equation}
\operatorname{Stop}(S_t)=\mathbf 1\!\left[
\begin{aligned}
 &\mathcal H(P,i_t^*)=1,\quad m_t\geq\tau_{\mathrm{sem}},\\
 &d_t^{\mathrm{spec}}\geq\tau_z,\quad \eta_t=0
\end{aligned}
\right],
\end{equation}
where $\mathcal H$ checks the incumbent's hard constraints and $\eta_t$ counts unresolved required references or operators. The score margin measures separation in the ranking, and the spectral test measures separation around the incumbent.

A challenger $j$ replaces $i_t^*$ when $s_j^t-s_{i_t^*}^t\geq\tau_a$ and it satisfies at least the same hard constraints. Otherwise the state retains the incumbent. Unresolved attributes trigger attribute checks, uncertain boxes trigger crop re-detection, and missing references trigger reference detection. An empty set restores the last valid named set. Verification returns the incumbent's box on \textsc{Stop} and $\bot$ on \textsc{Reject}. At the budget limit, inference returns the best verified active box or rejects. The execution trace stores states, actions, and termination decisions.

The technical supplement provides the kernel and scoring definitions, parameter settings, controller prompts, action schemas, and evaluation protocol.

\begin{algorithm}[!htbp]
\caption{Training-free inference with SpecGround.}
\label{alg:specground}
\fontsize{9pt}{9.5pt}\selectfont
\begin{algorithmic}[1]
\REQUIRE Image $I$, expression $q$, budget $T$
\ENSURE Box $b^*$ or rejection
\STATE $P\leftarrow\operatorname{Compile}(q)$; $S_0\leftarrow\operatorname{Bootstrap}(I,P)$
\STATE $(v_0,b_0)\leftarrow\operatorname{Verify}(S_0,P)$
\IF{$v_0\in\{\textsc{Stop},\textsc{Reject}\}$}
  \RETURN $b_0$
\ENDIF
\FOR{$t=0$ to $T-1$}
  \STATE $\hat a_t\leftarrow\pi_{\mathrm{LLM}}(\phi(S_t,P))$
  \STATE $a_t\leftarrow\operatorname{Validate}(\hat a_t,S_t)$
  \STATE $o_t\leftarrow\operatorname{Execute}(a_t,I,S_t)$
  \STATE $S_{t+1}\leftarrow\mathcal T(S_t,a_t,o_t)$
  \STATE $(v_{t+1},b_{t+1})\leftarrow\operatorname{Verify}(S_{t+1},P)$
  \IF{$v_{t+1}\in\{\textsc{Stop},\textsc{Reject}\}$}
    \RETURN $b_{t+1}$
  \ENDIF
\ENDFOR
\RETURN best verified active box or rejection
\end{algorithmic}
\end{algorithm}

\section{Experiments}
\label{sec:exp}

\subsection{Setup}
We evaluate SpecGround on the standard RefCOCO, RefCOCO+, and RefCOCOg REC splits \cite{yu2016refcoco,mao2016refcocog}, totaling 57,457 expressions. A prediction is correct when its IoU with the ground-truth box is at least 0.5. Rejections count as misses. We report top-1 Acc@0.5, mean IoU, proposal Recall@0.5, and tool calls. Overall metrics are weighted by split size. Ground-truth boxes and categories are used only for evaluation.

We test three frozen perception backends: Rex-Omni \cite{li2025rexomni}, GroundingDINO-T \cite{liu2024groundingdino}, and YOLO-World \cite{cheng2024yoloworld}. Each direct baseline and paired SpecGround variant share a checkpoint, preprocessing, split, and coordinate conversion. The frozen Qwen3.6-35B controller uses deterministic schema-constrained decoding. Proposal memory merges compatible boxes at IoU 0.75. The affinity graph uses $k=5$ neighbors and up to four positive modes before tie expansion. Each episode allows up to 12 actions and five detector calls. Episodes with a cached plan and a verified bootstrap state use no controller calls. All model parameters remain frozen. RefCOCO-family data are used exclusively for evaluation.

The backends span strong (Rex-Omni), intermediate (GroundingDINO-T), and weak (YOLO-World) initial perception states. We use GroundingDINO-T for ablations and controls because its intermediate accuracy leaves room for both proposal recovery and better candidate selection.

\subsection{Main Results}
\begin{table}[t]
\caption{Weighted results on 57,457 expressions. Recall is proposal Recall@0.5. Ctrl. counts Qwen calls on plan-cache misses and in the action loop. Det. counts detector calls. Both call counts are means per expression. Reported gains are computed from unrounded values.}
\label{tab:overall}
\centering
\small
\setlength{\tabcolsep}{4pt}
\begin{tabular*}{0.86\linewidth}{@{\extracolsep{\fill}}lrrrrr@{}}
\toprule
Method & Acc@0.5 & mIoU & Recall & Ctrl. & Det.\\
\midrule
Rex-Omni & 83.69 & 77.83 & 85.13 & 0.000 & 1.000\\
SpecGround (Rex) & \textbf{84.78} & \textbf{78.91} & \textbf{92.08} & 0.833 & 2.000\\
GroundingDINO-T & 53.45 & 53.27 & 74.25 & 0.000 & 1.000\\
SpecGround (DINO-T) & \textbf{64.54} & \textbf{62.86} & \textbf{88.46} & 0.924 & 1.866\\
YOLO-World & 40.80 & 41.45 & 71.36 & 0.000 & 1.000\\
SpecGround (YOLO) & \textbf{58.16} & \textbf{56.71} & \textbf{78.74} & 0.870 & 1.866\\
\bottomrule
\end{tabular*}
\end{table}

\begin{table}[t]
\caption{Top-1 Acc@0.5 on the RefCOCO family. The top block reports published results of training-free REC baselines (``--'' denotes splits or averages not evaluated in the original paper; VIRO uses GroundingDINO inclusive accuracy). The bottom block compares each frozen backend with and without SpecGround. Avg. is the unweighted mean over all eight splits. Bold marks the better result in each pair.}
\centering
\scriptsize
\resizebox{\textwidth}{!}{\begin{tabular}{lccccccccc}
\toprule
Method & \multicolumn{3}{c}{RefCOCO} & \multicolumn{3}{c}{RefCOCO+} & \multicolumn{2}{c}{RefCOCOg} & Avg.\\
\cmidrule(lr){2-4}\cmidrule(lr){5-7}\cmidrule(lr){8-9}
& val & testA & testB & val & testA & testB & val & test & \\
\midrule
ReCLIP \cite{subramanian2022reclip} & 45.8 & 46.7 & 45.2 & 45.3 & 48.5 & 42.7 & 57.0 & 56.2 & 48.4\\
Red Circle \cite{shtedritski2023redcircle} & 49.8 & 58.6 & 39.9 & 55.3 & 63.9 & 45.4 & 59.4 & 58.9 & 53.9\\
GroundVLP \cite{shen2023groundvlp} & 59.1 & 69.2 & 48.7 & 61.8 & 70.6 & 51.0 & 69.1 & 69.0 & 62.3\\
GroundingAgent \cite{luo2025groundingagent} & 67.1 & 73.3 & 60.1 & 62.4 & 67.6 & 53.8 & 67.9 & 68.8 & 65.1\\
NAVER \cite{huang2025naver} & -- & 70.1 & -- & -- & 64.1 & -- & -- & 69.5 & --\\
VIRO \cite{chen2026viro} & 68.1 & 71.9 & 60.8 & 56.5 & 63.3 & 46.2 & 66.0 & 66.3 & 62.4\\
SGREC \cite{wu2026sgrec} & 66.78 & 71.38 & 64.14 & 57.17 & 61.49 & 53.43 & 73.28 & 72.97 & 65.08\\
\midrule
Rex-Omni & 87.69 & 89.48 & 83.83 & 80.37 & 85.12 & 72.94 & 83.66 & 84.07 & 83.40\\
\textbf{SpecGround (Rex)} & \textbf{89.07} & \textbf{89.94} & \textbf{84.34} & \textbf{80.96} & \textbf{85.96} & \textbf{73.25} & \textbf{85.80} & \textbf{86.04} & \textbf{84.42}\\
GroundingDINO-T & 50.45 & 56.92 & 45.02 & 51.32 & 56.79 & 46.14 & 60.56 & 59.74 & 53.37\\
\textbf{SpecGround (DINO-T)} & \textbf{67.13} & \textbf{70.81} & \textbf{61.73} & \textbf{58.63} & \textbf{64.06} & \textbf{53.65} & \textbf{69.36} & \textbf{69.41} & \textbf{64.35}\\
YOLO-World & 38.74 & 45.40 & 33.50 & 38.12 & 42.77 & 34.34 & 45.77 & 46.90 & 40.69\\
\textbf{SpecGround (YOLO)} & \textbf{60.93} & \textbf{68.53} & \textbf{52.52} & \textbf{53.44} & \textbf{59.71} & \textbf{45.76} & \textbf{61.29} & \textbf{61.00} & \textbf{57.90}\\
\bottomrule
\end{tabular}}
\label{tab:main}
\end{table}

\begin{figure}[!htbp]
\centering
\includegraphics[width=\textwidth]{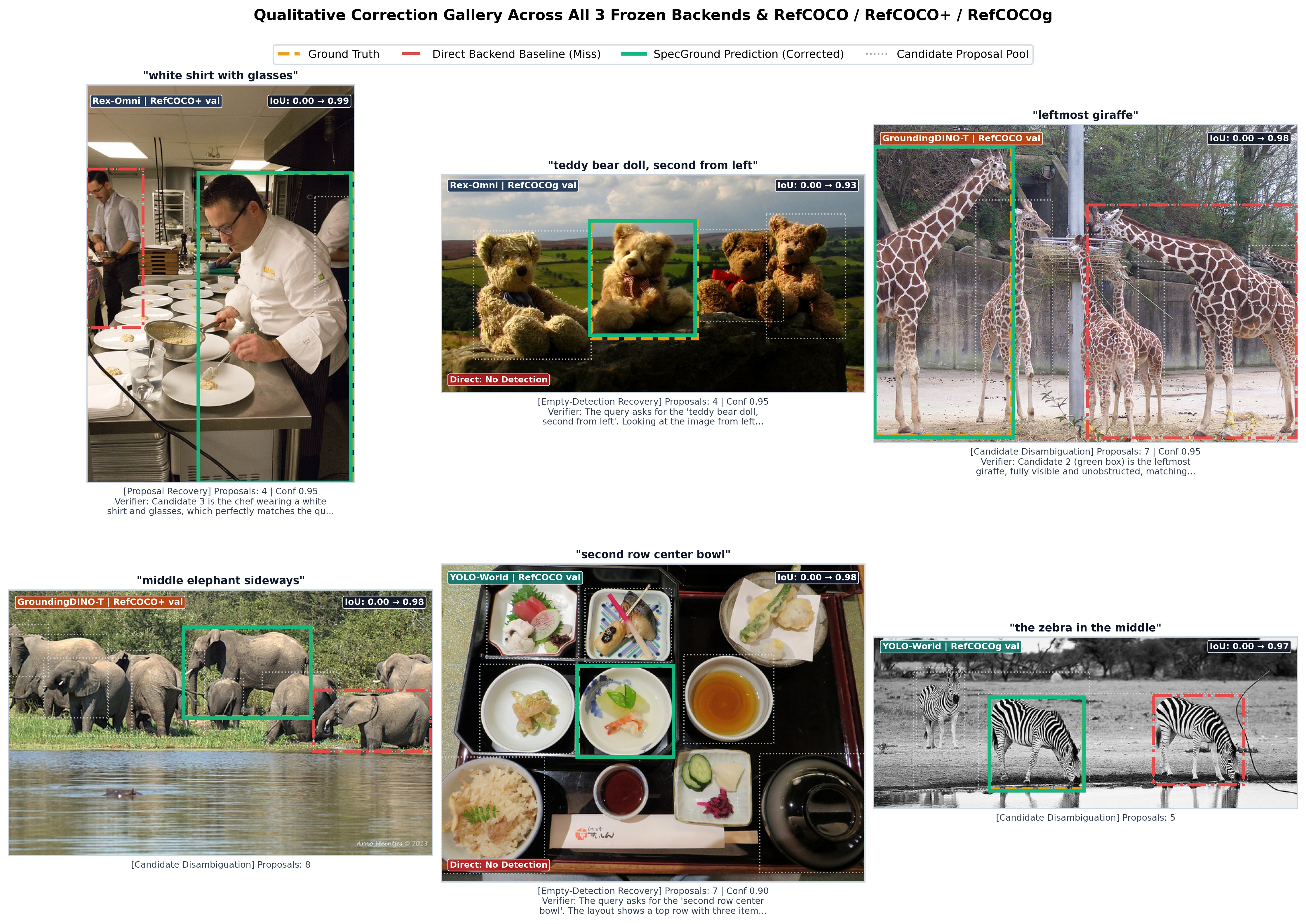}
\caption{Qualitative correction gallery across all three frozen perception backends and the RefCOCO, RefCOCO+, and RefCOCOg benchmarks. SpecGround recovers targets missed or dropped by direct detection (top-left, top-center, bottom-center) and resolves spatial, ordinal, and attribute competition among multiple proposals (top-right, bottom-left, bottom-right).}
\label{fig:demo-refcoco}
\end{figure}

Tables~\ref{tab:overall} and~\ref{tab:main} show that SpecGround improves every frozen backend on all eight splits. With Rex-Omni, SpecGround reaches an unweighted eight-split mean of 84.42\%, surpassing all training-free REC baselines in Table~\ref{tab:main}. Even with lightweight GroundingDINO-T, SpecGround averages 64.35\% across all eight splits---outperforming GroundingDINO-based VIRO (62.4\%) on six of eight splits---and averages 68.09\% on the three splits evaluated by NAVER (67.9\%). Across all 57,457 expressions, the matched comparisons in Table~\ref{tab:overall} show weighted Acc@0.5 gains of 1.09, 11.09, and 17.36 percentage points for Rex-Omni, GroundingDINO-T, and YOLO-World, respectively, with corresponding gains in mean IoU and proposal recall. Table~\ref{tab:main} focuses on training-free bounding-box REC pipelines, complementing supervised grounding reasoners~\cite{li2025rexthinker,wang2026vgent} and VQA evidence-retrieval methods~\cite{gropl2026entropy} discussed in Section~\ref{sec:related}. Rex-Omni starts from the strongest direct result and receives the smallest absolute gain. Figure~\ref{fig:splitgains} shows that Rex-Omni gains most on RefCOCOg val/test, while GroundingDINO-T and YOLO-World gain most on the RefCOCO splits. Figure~\ref{fig:demo-refcoco} illustrates representative corrections across all three frozen backends and datasets, spanning both proposal recovery and multi-candidate disambiguation.

Table~\ref{tab:overall} separates proposal coverage from final selection through Recall@0.5 and top-1 accuracy. GroundingDINO-T gains 14.20 points in recall and 11.09 in accuracy. For YOLO-World, the gap between recall and accuracy narrows from 30.56 to 20.58 points as accuracy improves faster than recall. Rex-Omni starts with a gap of 1.44 points and gains 6.96 points in recall, increasing the pool of usable proposals even though top-1 accuracy rises by just 1.09 points. These patterns distinguish changes in proposal availability from changes in the final output. The paired systems use about two detector calls per expression on average.

\subsection{Corrections and Regressions}
For every expression, we compare the direct backend with its paired SpecGround prediction. A case is corrected when the direct result is wrong and SpecGround is correct, and regressed in the opposite case.

\begin{table}[t]
\caption{Paired changes over 57,457 expressions. Corr. and Regr. count corrections and regressions. Same C and Same W count cases that remain correct and wrong, respectively.}
\centering
\small
\setlength{\tabcolsep}{4pt}
\begin{tabular*}{0.86\linewidth}{@{\extracolsep{\fill}}lrrrrr@{}}
\toprule
Backend & Corr. & Regr. & Same C & Same W & $\Delta$Acc\\
\midrule
Rex-Omni & 1,249 & 625 & 47,462 & 8,121 & +1.09\\
GroundingDINO-T & 7,281 & 908 & 29,802 & 19,466 & +11.09\\
YOLO-World & 10,915 & 943 & 22,502 & 23,097 & +17.36\\
\bottomrule
\end{tabular*}
\label{tab:paired}
\end{table}

In Table~\ref{tab:paired}, corrections outnumber regressions by 2.00$\times$, 8.02$\times$, and 11.57$\times$ for Rex-Omni, GroundingDINO-T, and YOLO-World, respectively. Net gains range from 624 to 9,972 correct predictions.

\begin{figure}[!htbp]
\centering
\captionsetup{hypcap=false}
\begin{minipage}[t]{0.485\linewidth}
  \centering
  \vspace{0pt}
  \includegraphics[width=\linewidth]{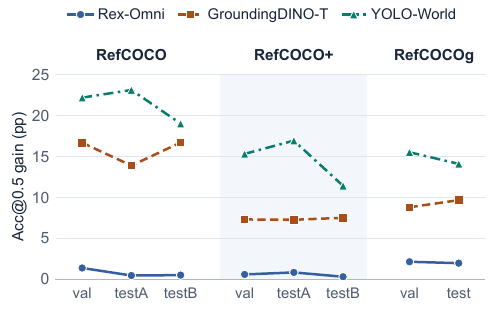}
  \caption{Gain in top-1 Acc@0.5 (percentage points) over direct detection on each RefCOCO-family split.}
  \label{fig:splitgains}
\end{minipage}\hfill
\begin{minipage}[t]{0.485\linewidth}
  \centering
  \vspace{0pt}
  \includegraphics[width=\linewidth]{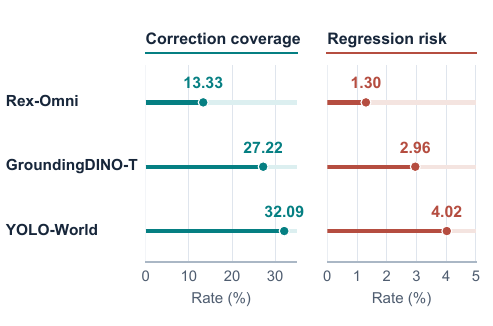}
  \caption{Correction coverage among direct-backend errors and regression risk among direct-backend correct cases. The two panels use separate percentage scales.}
  \label{fig:riskfrontier}
\end{minipage}
\end{figure}

We divide corrections by the number of baseline errors and regressions by the number of baseline successes. Figure~\ref{fig:riskfrontier} reports correction coverage and regression risk of 13.33\% and 1.30\% for Rex-Omni, 27.22\% and 2.96\% for GroundingDINO-T, and 32.09\% and 4.02\% for YOLO-World. SpecGround recovers a larger share of baseline errors on the two weaker backends and preserves 95.98\% or more of each backend's correct predictions.

The fraction of expressions whose correctness changes also varies across backends. It is 3.26\% for Rex-Omni, 14.25\% for GroundingDINO-T, and 20.64\% for YOLO-World. Among these changes, corrections account for 66.65\%, 88.91\%, and 92.05\%, respectively. This view separates how often inference changes correctness from how often such changes help. For Rex-Omni, the paired counts show that both quantities matter: 1,249 expressions are corrected, and 625 initially correct results regress.

\subsection{Ablations and Controls}
Table~\ref{tab:ablation} compares three component ablations and two multi-round controls on GroundingDINO-T across all 57,457 expressions. The component ablations use the same frozen Qwen controller, detector checkpoint, and inference budgets as the full system. The affinity ablation also removes the spectral state because the normalized Laplacian depends on $W$.

\textbf{Graph-density} uses graph density as a simple signal for candidate competition in place of the spectral description. \textbf{Flat-state} passes the inputs directly to Qwen for multi-round detection without SpecGround's persistent dual-graph state.

\begin{table}[t]
\caption{Ablations and multi-round controls on GroundingDINO-T. Acc@0.5 and mIoU are percentages. Corr. and Regr. count corrections and regressions relative to direct detection. Det. is the mean detector calls per expression.}
\label{tab:ablation}
\centering
\small
\setlength{\tabcolsep}{4pt}
\begin{tabular*}{0.86\linewidth}{@{\extracolsep{\fill}}lrrrrr@{}}
\toprule
Variant & Acc@0.5 & mIoU & Corr. & Regr. & Det.\\
\midrule
SpecGround & \textbf{64.54} & \textbf{62.86} & \textbf{7,281} & \textbf{908} & 1.866\\
$-$ Relation graph & 61.88 & 60.21 & 6,035 & 1,191 & 1.924\\
$-$ Affinity graph & 60.04 & 59.33 & 5,885 & 2,098 & 1.801\\
$-$ Spectral state & 61.32 & 60.00 & 6,036 & 1,513 & 1.812\\
\midrule
Graph-density & 57.04 & 56.33 & 5,545 & 3,482 & 1.961\\
Flat-state & 55.54 & 55.33 & 2,887 & 1,685 & 1.422\\
\bottomrule
\end{tabular*}
\end{table}

\paragraph{Component ablations.}
Removing the relation graph lowers Acc@0.5 by 2.66 percentage points and yields 1,246 fewer corrections. Removing the affinity graph together with the spectral state produces the largest drop among the three ablations, at 4.50 points. With the affinity graph still in place, removing only the spectral state lowers accuracy by 3.22 points and increases regressions from 908 to 1,513. The spectral state improves final decisions even when the system already tracks pairwise affinities.

The two variants without the spectral state also let us compare inference with and without the affinity graph. Keeping the graph raises accuracy from 60.04\% to 61.32\% at nearly the same detector call count (1.801 versus 1.812). It adds 151 corrections and avoids 585 regressions. The largest difference between these two variants is how many correct baseline predictions they preserve.

\paragraph{Multi-round controls.}
Flat-state reaches 55.54\% Acc@0.5, a gain of 2.09 points over direct detection. Graph-density reaches 57.04\% and corrects 5,545 baseline errors, with 3,482 regressions. SpecGround reaches 64.54\%, ahead of Graph-density by 7.50 points and Flat-state by 9.00 points. It corrects more baseline errors and preserves more baseline successes than either control.

\paragraph{Detector calls.}
Graph-density and the variant without the relation graph use 1.961 and 1.924 detector calls per expression, respectively. SpecGround achieves higher accuracy with 1.866 calls per expression. Removing the spectral state saves 0.054 calls per expression and increases regressions.

\paragraph{Corrections versus regressions.}
The paired counts show how the two controls reach their final accuracy. Relative to Flat-state, Graph-density corrects 2,658 more baseline errors and introduces 1,797 more regressions, for a net gain of 861 correct predictions. The full model improves on both sides of this comparison. Relative to Graph-density, it adds 1,736 corrections and avoids 2,574 regressions. Avoiding regressions accounts for more than half of the 4,310 additional correct predictions. These counts quantify the gain from preserving correct baseline results as well as from recovering errors.

\begin{table}[t]
\caption{Point-in-Mask accuracy on RefSpatial-Expand-Bench Location. Scores are percentages, with successful predictions shown in parentheses. Valid is the number of usable point predictions out of 241. $\Delta$ is the overall change in percentage points after adding SpecGround.}
\label{tab:refspatial}
\centering
\renewcommand{\arraystretch}{1.12}
\begin{tabular*}{\textwidth}{@{\extracolsep{\fill}}lrrrrr@{}}
\toprule
Method & Valid & Overall (241) & Indoor (115) & Outdoor (126) & $\Delta$ Overall\\
\midrule
Rex-Omni & 232 & 52.28 (126) & 48.70 (56) & 55.56 (70) & \\
\quad + SpecGround & 229 & \textbf{53.94 (130)} & \textbf{50.43 (58)} & \textbf{57.14 (72)} & +1.66\\
\midrule
GroundingDINO & 241 & 24.48 (59) & 26.96 (31) & 22.22 (28) & \\
\quad + SpecGround & 237 & \textbf{38.59 (93)} & \textbf{40.87 (47)} & \textbf{36.51 (46)} & +14.11\\
\midrule
YOLO-World & 193 & 12.45 (30) & 13.04 (15) & 11.90 (15) & \\
\quad + SpecGround & 200 & \textbf{19.92 (48)} & \textbf{20.00 (23)} & \textbf{19.84 (25)} & +7.47\\
\bottomrule
\end{tabular*}
\end{table}

\subsection{Inference Traces}
Each episode records the candidate set, the evidence for relation edges, and the action that changes the state. Stable node identifiers link a candidate to its earlier observations after a crop or a new detector call. For relation filtering, the executor records the supporting reference and the target candidates it removes. For verification, the trace records the semantic margin and nearest spectral rival along with the termination reason.

\begin{figure}[!htbp]
\centering
\includegraphics[width=\textwidth]{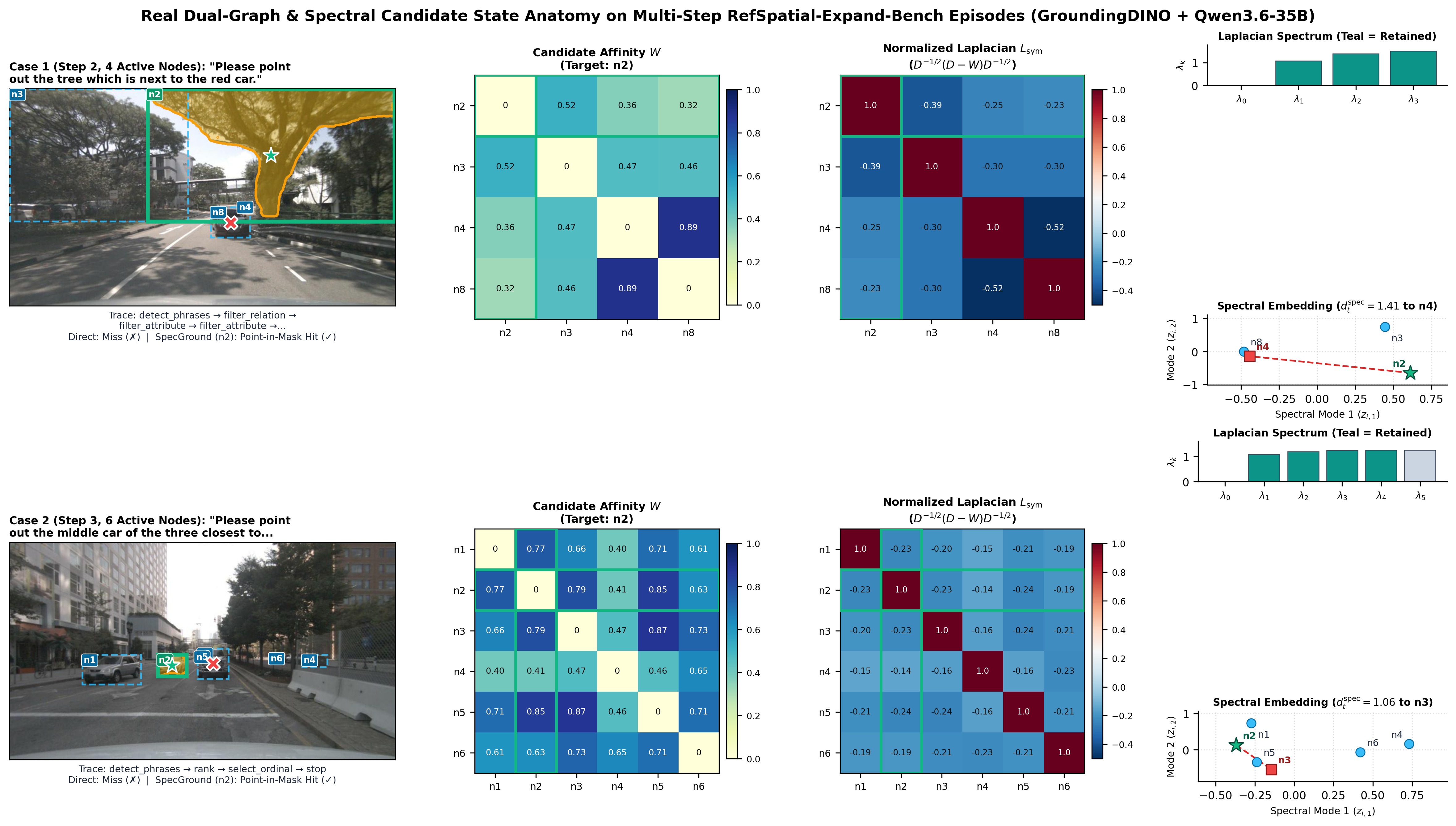}
\caption{Real dual-graph and spectral state anatomy on two multi-step RefSpatial-Expand-Bench episodes (GroundingDINO with Qwen3.6-35B). From left to right: scene image with ground-truth mask, numbered candidate nodes, direct-baseline miss ($\times$), and SpecGround hit ($\star$); candidate-affinity matrix $W$; symmetric normalized Laplacian $L_{\mathrm{sym}}$; and Laplacian eigenvalue spectrum with a 2D projection onto the first two positive modes $(z_{i,1}, z_{i,2})$. Distances $d_t^{\mathrm{spec}}$ to the nearest spectral rival are computed over the full retained spectral embedding ($r_t\le 4$). In Case~1, candidates \texttt{n4} and \texttt{n8} exhibit strong pairwise affinity ($W_{4,8}=0.89$) and appear close in the two-dimensional spectral projection. The nearest-competitor distance of the target tree \texttt{n2}, computed over all retained spectral modes, is $d_t^{\mathrm{spec}}=1.41$.}
\label{fig:demo-spectral}
\end{figure}

These records distinguish failure modes that produce the same classification in Table~\ref{tab:paired}. If a usable box appears only after a detector call, the trace identifies when it entered proposal memory. If that box was already present, the trace instead exposes the filter, score update, or stopping decision that determined whether it survived. The same record makes a regression inspectable when a challenger replaces a correct initial prediction. Figure~\ref{fig:demo-spectral} visualizes two real multi-step traces end-to-end, showing the active candidate nodes overlaid on the scene alongside the exact candidate-affinity matrix $W$, symmetric normalized Laplacian $L_{\mathrm{sym}}$, Laplacian eigenvalue spectrum, and a 2D projection of the spectral embedding (with separation $d_t^{\mathrm{spec}}$ from the nearest competitor computed over the full retained modes).

\subsection{Cross-Dataset Evaluation}
\label{sec:refspatial}
We evaluate point localization on the Location split of RefSpatial-Expand-Bench~\cite{an2025refspatialexpand,zhou2025roborefer}. The split contains 241 expressions in cluttered scenes, with 115 indoor and 126 outdoor samples. Each expression identifies one object through one to three spatial reasoning steps. The split contains 54, 129, and 58 samples at these three levels, so 187 expressions require at least two steps. The benchmark counts the anchor objects and spatial relations used to constrain the search. For example, finding the second object from the left on the nearest platform first requires identifying the platform and then ranking the objects on it.

\paragraph{Evaluation protocol.}
We run SpecGround with frozen Qwen3.6-35B and compare it with direct detection for Rex-Omni, GroundingDINO, and YOLO-World. SpecGround receives the RGB image and the full referring expression. The controller and detector run before point conversion. Both variants use the same output adapter. After mapping the final box back to the original image, we take its center and normalize its coordinates by the image width and height. For a box $(x_1,y_1,x_2,y_2)$ in an image of size $W\times H$, the predicted point is
\begin{equation}
 \left(\frac{x_1+x_2}{2W},\,\frac{y_1+y_2}{2H}\right).
\end{equation}
The evaluator maps a normalized point $(p_x,p_y)$ to the pixel at $(\lfloor Wp_x\rfloor,\lfloor Hp_y\rfloor)$ and counts a hit if that pixel belongs to the ground-truth mask. Masks are used only for scoring. All expressions enter the denominator, including those with no valid prediction. We report the number of valid predictions alongside accuracy to distinguish how often the systems produce a point from how often they hit the target.

\paragraph{Results.}
SpecGround improves Point-in-Mask accuracy with all three backends in both scene types (Table~\ref{tab:refspatial}). GroundingDINO gains 34 hits, with 16 more indoors and 18 more outdoors. The gains in accuracy are similar in the two settings (+13.91 and +14.29 percentage points). YOLO-World adds 18 hits, and Rex-Omni adds four.

\begin{figure}[!htbp]
\centering
\includegraphics[width=\textwidth]{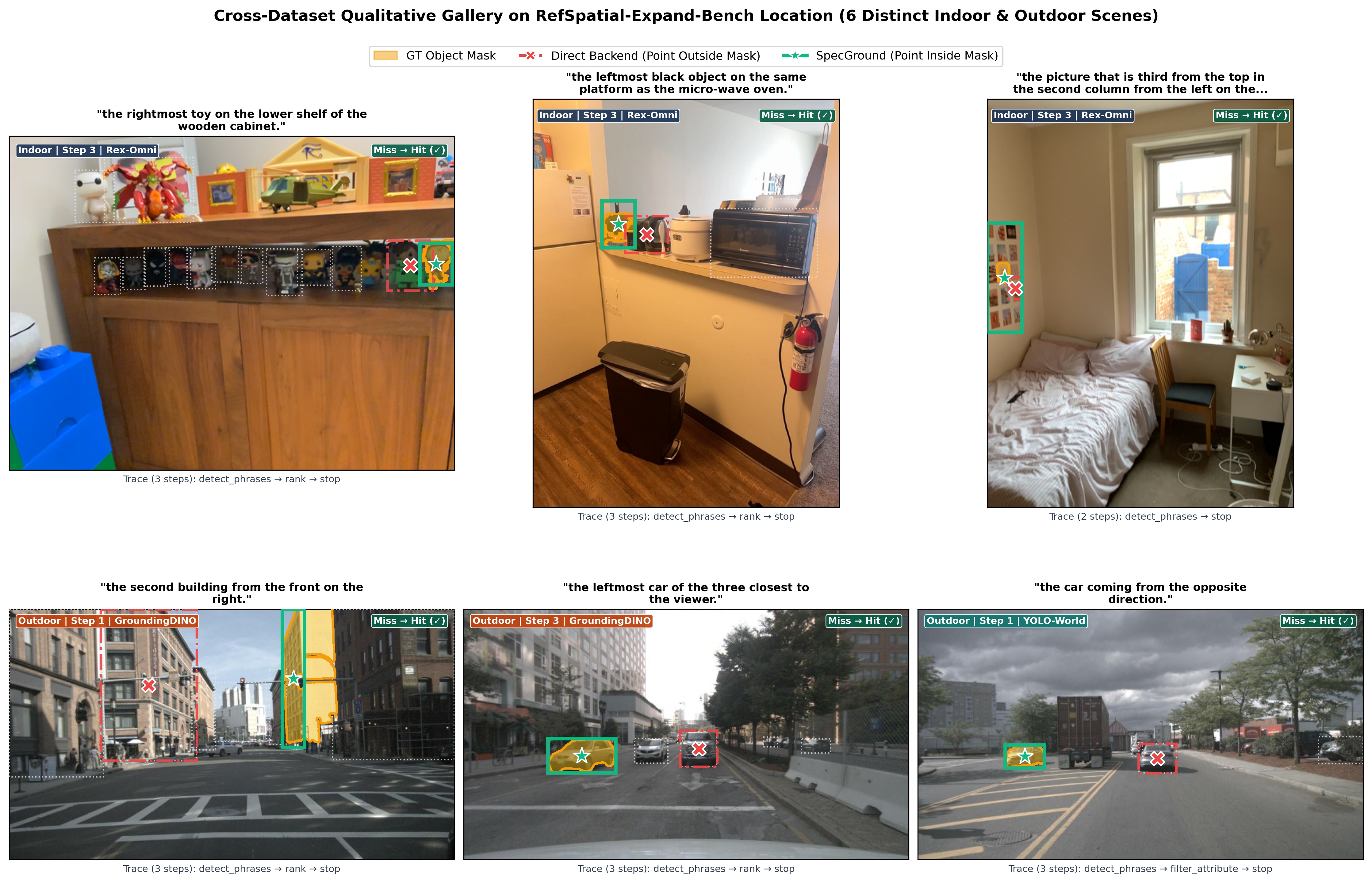}
\caption{Qualitative cross-dataset examples on RefSpatial-Expand-Bench Location across six distinct indoor (top) and outdoor (bottom) scenes spanning 1-to-3 step spatial reasoning and all three perception backends. Direct detection predicts points outside the ground-truth mask ($\times$), whereas SpecGround's multi-step reasoning places the final box center inside the target mask ($\star$).}
\label{fig:demo-refspatial}
\end{figure}

Hit rates among valid outputs rise from 54.31\% to 56.77\% for Rex-Omni, from 24.48\% to 39.24\% for GroundingDINO, and from 15.54\% to 24.00\% for YOLO-World. GroundingDINO and Rex-Omni gain hits with fewer valid outputs. YOLO-World produces seven more valid outputs and gains 18 hits. Table~\ref{tab:refspatial} scores all expressions, and Figure~\ref{fig:demo-refspatial} shows six qualitative indoor and outdoor successes across all three frozen backends.

\subsection{Limitations}
Targets absent from all proposal sets remain unrecoverable. Relations involving depth, orientation, or actions require evidence beyond 2D box geometry. A relation filter can therefore select the wrong object if the reference object is missing or mislocalized. Multi-step inference adds overhead, which we report in tool calls.

Point-in-Mask scores the box center against the object mask, so a tight box can miss a thin or occluded mask. Each hit changes the overall score by 0.41 percentage points. The cross-dataset evaluation covers Location queries, which refer to target objects.

\FloatBarrier
\section{Conclusions}

SpecGround tracks typed target--reference relations in a scene graph and models competition among active proposals in a candidate-affinity graph. The normalized Laplacian supplies spectral distances for verification as the candidate set changes. A frozen controller selects actions, and deterministic operators execute them and record the resulting state changes. SpecGround improves all three perception backends on every RefCOCO-family split. On GroundingDINO-T, the full system outperforms all component ablations and both multi-round controls. It also improves point localization with each backend in both indoor and outdoor scenes on RefSpatial-Expand-Bench, using the center of the final box as the predicted point.

\bibliographystyle{ieeenat_fullname}
\bibliography{main}

@String(IJCV = {Int. J. Comput. Vis.})

@String(CVPR= {IEEE Conf. Comput. Vis. Pattern Recog.})

@String(ICCV= {Int. Conf. Comput. Vis.})

@String(ECCV= {Eur. Conf. Comput. Vis.})

@String(ICASSP=	{ICASSP})

@String(ICLR = {Int. Conf. Learn. Represent.})

@String(AAAI = {AAAI})

@String(IJCV  = {IJCV})

@String(CVPR  = {CVPR})

@String(ICCV  = {ICCV})

@String(ECCV  = {ECCV})

@String(ICLR  = {ICLR})

@inproceedings{yu2016refcoco,
  title={Modeling Context in Referring Expressions},
  author={Yu, Licheng and Poirson, Patrick and Yang, Shan and Berg, Alexander C. and Berg, Tamara L.},
  booktitle={ECCV},
  pages={69--85},
  year={2016}
}

@inproceedings{mao2016refcocog,
  title={Generation and Comprehension of Unambiguous Object Descriptions},
  author={Mao, Junhua and Huang, Jonathan and Toshev, Alexander and Camburu, Oana and Yuille, Alan and Murphy, Kevin},
  booktitle={CVPR},
  pages={11--20},
  year={2016}
}

@inproceedings{yu2018mattnet,
  title={{MAttNet}: Modular Attention Network for Referring Expression Comprehension},
  author={Yu, Licheng and Lin, Zhe and Shen, Xiaohui and Yang, Jimei and Lu, Xin and Bansal, Mohit and Berg, Tamara L.},
  booktitle={CVPR},
  pages={1307--1315},
  year={2018}
}

@article{hong2022language,
  title={Learning to Compose and Reason with Language Tree Structures for Visual Grounding},
  author={Hong, Richang and Liu, Daqing and Mo, Xiaoyu and He, Xiangnan and Zhang, Hanwang},
  journal={IEEE TPAMI},
  volume={44},
  number={2},
  pages={684--696},
  year={2022}
}

@inproceedings{deng2022transvg,
  title={{TransVG}: End-to-End Visual Grounding with Transformers},
  author={Deng, Jiajun and Yang, Zhengyuan and Chen, Tianlang and Zhou, Wengang and Li, Houqiang},
  booktitle={ICCV},
  pages={1769--1779},
  year={2021}
}

@inproceedings{kamath2021mdetr,
  title={{MDETR}: Modulated Detection for End-to-End Multi-Modal Understanding},
  author={Kamath, Aishwarya and Singh, Mannat and LeCun, Yann and Synnaeve, Gabriel and Misra, Ishan and Carion, Nicolas},
  booktitle={ICCV},
  pages={1780--1790},
  year={2021}
}

@inproceedings{li2022glip,
  title={Grounded Language-Image Pre-Training},
  author={Li, Liunian Harold and Zhang, Pengchuan and Zhang, Haotian and Yang, Jianwei and Li, Chunyuan and Zhong, Yiwu and Wang, Lijuan and Yuan, Lu and Zhang, Lei and Hwang, Jenq-Neng and Chang, Kai-Wei and Gao, Jianfeng},
  booktitle={CVPR},
  pages={10965--10975},
  year={2022}
}

@inproceedings{liu2024groundingdino,
  title={{Grounding DINO}: Marrying {DINO} with Grounded Pre-Training for Open-Set Object Detection},
  author={Liu, Shilong and Zeng, Zhaoyang and Ren, Tianhe and Li, Feng and Zhang, Hao and Yang, Jie and Jiang, Qing and Li, Chunyuan and Yang, Jianwei and Su, Hang and others},
  booktitle={ECCV},
  pages={38--55},
  year={2024}
}

@misc{peng2023kosmos2,
  title={{Kosmos-2}: Grounding Multimodal Large Language Models to the World},
  author={Peng, Zhiliang and Wang, Wenhui and Dong, Li and Hao, Yaru and Huang, Shaohan and Ma, Shuming and Wei, Furu},
  howpublished={arXiv preprint arXiv:2306.14824},
  year={2023},
  eprint={2306.14824},
  archivePrefix={arXiv}
}

@inproceedings{subramanian2022reclip,
  title={{ReCLIP}: A Strong Zero-Shot Baseline for Referring Expression Comprehension},
  author={Subramanian, Sanjay and Merrill, William and Darrell, Trevor and Gardner, Matt and Singh, Sameer and Rohrbach, Anna},
  booktitle={ACL},
  pages={5198--5215},
  year={2022}
}

@inproceedings{shtedritski2023redcircle,
  title={What Does {CLIP} Know about a Red Circle? Visual Prompt Engineering for {VLMs}},
  author={Shtedritski, Aleksandar and Rupprecht, Christian and Vedaldi, Andrea},
  booktitle={ICCV},
  pages={11987--11997},
  year={2023}
}

@inproceedings{shen2023groundvlp,
  title={{GroundVLP}: Harnessing Zero-Shot Visual Grounding from Vision-Language Pre-Training and Open-Vocabulary Object Detection},
  author={Shen, Haozhan and Zhao, Tiancheng and Zhu, Mingwei and Yin, Jianwei},
  booktitle={Proceedings of the AAAI Conference on Artificial Intelligence},
  volume={38}, number={5}, pages={4766--4775}, year={2024},
  doi={10.1609/aaai.v38i5.28278}
}

@inproceedings{luo2025groundingagent,
  title={Connecting the Dots: Training-Free Visual Grounding via Agentic Reasoning},
  author={Luo, Liqin and Chen, Guangyao and Zheng, Xiawu and Dai, Yongxing and Zou, Yixiong and Tian, Yonghong},
  booktitle={Proceedings of the AAAI Conference on Artificial Intelligence}, pages={7671--7679}, year={2026}
}

@inproceedings{huang2025naver,
  title={{NAVER}: A Neuro-Symbolic Compositional Automaton for Visual Grounding with Explicit Logic Reasoning},
  author={Cai, Zhixi and Ke, Fucai and Jahangard, Simindokht and Garcia de la Banda, Maria and Haffari, Reza and Stuckey, Peter J. and Rezatofighi, Hamid},
  booktitle={ICCV},
  pages={24078--24089},
  year={2025}
}

@inproceedings{chen2026viro,
  title={{VIRO}: Robust and Efficient Neuro-Symbolic Reasoning with Verification for Referring Expression Comprehension},
  author={Park, Hyejin and Kwon, Junhyuk and Kwak, Suha and Ok, Jungseul},
  booktitle={CVPR}, pages={33426--33435}, year={2026}
}

@misc{li2025rexthinker,
  title={{Rex-Thinker}: Grounded Object Referring via Chain-of-Thought Reasoning},
  author={Jiang, Qing and Chen, Xingyu and Zeng, Zhaoyang and Yu, Junzhi and Zhang, Lei},
  howpublished={arXiv preprint arXiv:2506.04034},
  year={2025},
  eprint={2506.04034},
  archivePrefix={arXiv}
}

@misc{wang2026vgent,
  title={{VGent}: Visual Grounding via Modular Design for Disentangling Reasoning and Prediction},
  author={Kang, Weitai and Kuen, Jason and Ren, Mengwei and Wei, Zijun and Yan, Yan and Liu, Kangning},
  howpublished={arXiv preprint arXiv:2512.11099},
  year={2025},
  eprint={2512.11099},
  archivePrefix={arXiv}
}

@inproceedings{xu2017scenegraph,
  title={Scene Graph Generation by Iterative Message Passing},
  author={Xu, Danfei and Zhu, Yuke and Choy, Christopher B. and Fei-Fei, Li},
  booktitle={CVPR},
  pages={5410--5419},
  year={2017}
}

@article{shi2000normalized,
  title={Normalized Cuts and Image Segmentation},
  author={Shi, Jianbo and Malik, Jitendra},
  journal={IEEE TPAMI},
  volume={22},
  number={8},
  pages={888--905},
  year={2000}
}

@inproceedings{ng2002spectral,
  title={On Spectral Clustering: Analysis and an Algorithm},
  author={Ng, Andrew Y. and Jordan, Michael I. and Weiss, Yair},
  booktitle={NeurIPS},
  pages={849--856},
  year={2002}
}

@misc{li2025rexomni,
  title={Detect Anything via Next Point Prediction},
  author={Jiang, Qing and Huo, Junan and Chen, Xingyu and Xiong, Yuda and Zeng, Zhaoyang and Chen, Yihao and Ren, Tianhe and Yu, Junzhi and Zhang, Lei},
  howpublished={arXiv preprint arXiv:2510.12798},
  year={2025},
  eprint={2510.12798},
  archivePrefix={arXiv}
}

@inproceedings{cheng2024yoloworld,
  title={{YOLO-World}: Real-Time Open-Vocabulary Object Detection},
  author={Cheng, Tianheng and Song, Lin and Ge, Yixiao and Liu, Wenyu and Wang, Xinggang and Shan, Ying},
  booktitle={CVPR},
  pages={16901--16911},
  year={2024}
}

@article{li2023covlm,
  title={{CoVLM}: Composing Visual Entities and Relationships in Large Language Models via Communicative Decoding},
  author={Li, Junyan and Chen, Delin and Hong, Yining and Chen, Zhenfang and Chen, Peihao and Shen, Yikang and Gan, Chuang},
  journal={arXiv preprint arXiv:2311.03354},
  year={2023}
}

@inproceedings{yang2024fgvp,
  title={Fine-Grained Visual Prompting},
  author={Yang, Lingfeng and Wang, Yueze and Li, Xiang and Wang, Xinlong and Yang, Jian},
  booktitle={NeurIPS},
  year={2023}
}

@misc{yao2021cpt,
  title={{CPT}: Colorful Prompt Tuning for Pre-Trained Vision-Language Models},
  author={Yao, Yuan and Zhang, Ao and Zhang, Zhengyan and Liu, Zhiyuan and Chua, Tat-Seng and Sun, Maosong},
  howpublished={arXiv preprint arXiv:2109.11797},
  year={2021},
  eprint={2109.11797},
  archivePrefix={arXiv}
}

@inproceedings{liu2023vgdiffzero,
  title={{VGDiffZero}: Text-to-Image Diffusion Models Can Be Zero-Shot Visual Grounders},
  author={Liu, Xuyang and Huang, Siteng and Kang, Yachen and Chen, Honggang and Wang, Donglin},
  booktitle={ICASSP}, pages={2765--2769}, year={2024}
}

@inproceedings{han2023relvla,
  title={Zero-Shot Referring Expression Comprehension via Structural Similarity between Images and Captions},
  author={Han, Zeyu and Zhu, Fangrui and Lao, Qianru and Jiang, Huaizu},
  booktitle={CVPR}, pages={14364--14374}, year={2024}
}

@misc{chen2023shikra,
  title={Shikra: Unleashing Multimodal {LLM}'s Referential Dialogue Magic},
  author={Chen, Keqin and Zhang, Zhao and Zeng, Weili and Zhang, Richong and Zhu, Feng and Zhao, Rui},
  year={2023},
  howpublished={arXiv preprint arXiv:2306.15195},
  eprint={2306.15195},
  archivePrefix={arXiv}
}

@inproceedings{zhang2024gpt4roi,
  title={{GPT4RoI}: Instruction Tuning Large Language Model on Region-of-Interest},
  author={Zhang, Shilong and Sun, Peize and Chen, Shoufa and Xiao, Min and Shao, Wenqi and Zhang, Wenwei and Liu, Yu and Chen, Kai and Luo, Ping},
  booktitle={Computer Vision -- ECCV 2024 Workshops},
  series={Lecture Notes in Computer Science},
  volume={15630}, pages={52--70}, year={2025},
  doi={10.1007/978-3-031-91813-1_4}
}

@inproceedings{jiang2022pseudoq,
  title={{Pseudo-Q}: Generating Pseudo Language Queries for Visual Grounding},
  author={Jiang, Haojun and Lin, Yuanze and Han, Dongchen and Song, Shiji and Huang, Gao},
  booktitle={CVPR}, pages={15513--15523}, year={2022}
}

@inproceedings{yang2022unitab,
  title={{UniTAB}: Unifying Text and Box Outputs for Grounded Vision-Language Modeling},
  author={Yang, Zhengyuan and Gan, Zhe and Wang, Jianfeng and Hu, Xiaowei and Ahmed, Faisal and Liu, Zicheng and Lu, Yumao and Wang, Lijuan},
  booktitle={ECCV}, year={2022}
}

@inproceedings{wang2022ofa,
  title={{OFA}: Unifying Architectures, Tasks, and Modalities through a Simple Sequence-to-Sequence Learning Framework},
  author={Wang, Peng and Yang, An and Men, Rui and Lin, Junyang and Bai, Shuai and Li, Zhikang and Ma, Jianxin and Zhou, Chang and Zhou, Jingren and Yang, Hongxia},
  booktitle={ICML}, year={2022}
}

@inproceedings{yao2023react,
  title={{ReAct}: Synergizing Reasoning and Acting in Language Models},
  author={Yao, Shunyu and Zhao, Jeffrey and Yu, Dian and Du, Nan and Shafran, Izhak and Narasimhan, Karthik and Cao, Yuan},
  booktitle={ICLR}, year={2023}
}

@inproceedings{gupta2023visprog,
  title={Visual Programming: Compositional Visual Reasoning without Training},
  author={Gupta, Tanmay and Kembhavi, Aniruddha},
  booktitle={CVPR}, pages={14953--14962}, year={2023}
}

@inproceedings{suris2023vipergpt,
  title={{ViperGPT}: Visual Inference via {Python} Execution for Reasoning},
  author={Sur{\'\i}s, D{\'\i}dac and Menon, Sachit and Vondrick, Carl},
  booktitle={ICCV}, pages={11888--11898}, year={2023}
}

@article{krishna2017visualgenome,
  title={Visual Genome: Connecting Language and Vision Using Crowdsourced Dense Image Annotations},
  author={Krishna, Ranjay and Zhu, Yuke and Groth, Oliver and Johnson, Justin and Hata, Kenji and Kravitz, Joshua and Chen, Stephanie and Kalantidis, Yannis and Li, Li-Jia and Shamma, David and Bernstein, Michael and Fei-Fei, Li},
  journal={IJCV}, volume={123}, pages={32--73}, year={2017}
}

@inproceedings{hudson2019gqa,
  title={{GQA}: A New Dataset for Real-World Visual Reasoning and Compositional Question Answering},
  author={Hudson, Drew A. and Manning, Christopher D.},
  booktitle={CVPR}, year={2019}
}

@inproceedings{zellers2018motifs,
  title={Neural Motifs: Scene Graph Parsing with Global Context},
  author={Zellers, Rowan and Yatskar, Mark and Thomson, Sam and Choi, Yejin},
  booktitle={CVPR}, year={2018}
}

@inproceedings{tang2019vctree,
  title={Learning to Compose Dynamic Tree Structures for Visual Contexts},
  author={Tang, Kaihua and Zhang, Hanwang and Wu, Baoyuan and Luo, Wenhan and Liu, Wei},
  booktitle={CVPR}, year={2019}
}

@book{chung1997spectral,
  title={Spectral Graph Theory}, author={Chung, Fan R. K.}, publisher={American Mathematical Society}, year={1997}
}

@article{vonluxburg2007tutorial,
  title={A Tutorial on Spectral Clustering}, author={von Luxburg, Ulrike}, journal={Statistics and Computing}, volume={17}, pages={395--416}, year={2007}
}

@inproceedings{yang2019faoa,
  title={A Fast and Accurate One-Stage Approach to Visual Grounding},
  author={Yang, Zhengyuan and Gong, Boqing and Wang, Liwei and Huang, Wenbing and Yu, Dong and Luo, Jiebo},
  booktitle={ICCV}, year={2019}
}

@inproceedings{yang2019cmatt,
  title={Cross-Modal Relationship Inference for Grounding Referring Expressions},
  author={Yang, Sibei and Li, Guanbin and Yu, Yizhou},
  booktitle={Proceedings of the IEEE/CVF Conference on Computer Vision and Pattern Recognition},
  pages={4145--4154},
  month={June},
  year={2019}
}

@inproceedings{wang2019lgrans,
  title={Neighbourhood Watch: Referring Expression Comprehension via Language-Guided Graph Attention Networks},
  author={Wang, Peng and Wu, Qi and Cao, Jiewei and Shen, Chunhua and Gao, Lianli and van den Hengel, Anton},
  booktitle={CVPR}, pages={1960--1968}, year={2019}
}

@inproceedings{li2021reftr,
  title={Referring Transformer: A One-Step Approach to Multi-Task Visual Grounding},
  author={Li, Muchen and Sigal, Leonid},
  booktitle={NeurIPS}, year={2021}
}

@inproceedings{zhu2022seqtr,
  title={{SeqTR}: A Simple Yet Universal Network for Visual Grounding},
  author={Zhu, Chaoyang and Zhou, Yiyi and Shen, Yunhang and Luo, Gen and Pan, Xingjia and Lin, Mingbao and Chen, Chao and Cao, Liujuan and Sun, Xiaoshuai and Ji, Rongrong},
  booktitle={ECCV}, year={2022}
}

@inproceedings{minderer2022owlvit,
  title={Simple Open-Vocabulary Object Detection with Vision Transformers},
  author={Minderer, Matthias and Gritsenko, Alexey and Stone, Austin and Neumann, Maxim and Weissenborn, Dirk and Dosovitskiy, Alexey and Mahendran, Aravindh and Arnab, Anurag and Dehghani, Mostafa and Shen, Zhuoran and Wang, Xiao and Zhai, Xiaohua and Kipf, Thomas and Houlsby, Neil},
  booktitle={ECCV}, year={2022}
}

@inproceedings{shen2024ape,
  title={Aligning and Prompting Everything All at Once for Universal Visual Perception},
  author={Shen, Yunhang and Fu, Chaoyou and Chen, Peixian and Zhang, Mengdan and Li, Ke and Sun, Xing and Wu, Yunsheng and Lin, Shaohui and Ji, Rongrong},
  booktitle={CVPR}, pages={13193--13203}, year={2024}
}

@inproceedings{schick2023toolformer,
  title={Toolformer: Language Models Can Teach Themselves to Use Tools},
  author={Schick, Timo and Dwivedi-Yu, Jane and Dessi, Roberto and Raileanu, Roberta and Lomeli, Maria and Hambro, Eric and Zettlemoyer, Luke and Cancedda, Nicola and Scialom, Thomas},
  booktitle={NeurIPS}, year={2023}
}

@misc{shen2023hugginggpt,
  title={{HuggingGPT}: Solving {AI} Tasks with {ChatGPT} and Its Friends in Hugging Face},
  author={Shen, Yongliang and Song, Kaitao and Tan, Xu and Li, Dongsheng and Lu, Weiming and Zhuang, Yueting},
  howpublished={arXiv preprint arXiv:2303.17580},
  year={2023},
  eprint={2303.17580},
  archivePrefix={arXiv}
}

@misc{yang2023mmreact,
  title         = {{MM-REACT}: Prompting {ChatGPT} for Multimodal Reasoning and Action},
  author        = {Yang, Zhengyuan and
                   Li, Linjie and
                   Wang, Jianfeng and
                   Lin, Kevin and
                   Azarnasab, Ehsan and
                   Ahmed, Faisal and
                   Liu, Zicheng and
                   Liu, Ce and
                   Zeng, Michael and
                   Wang, Lijuan},
  howpublished  = {arXiv preprint arXiv:2303.11381},
  year          = {2023},
  eprint        = {2303.11381},
  archivePrefix = {arXiv},
  primaryClass  = {cs.CV},
  doi           = {10.48550/arXiv.2303.11381}
}

@inproceedings{subramanian2023codevqa,
  title={Modular Visual Question Answering via Code Generation},
  author={Subramanian, Sanjay and Narasimhan, Medhini and Khangaonkar, Kushal and Yang, Kevin and Nagrani, Arsha and Schmid, Cordelia and Zeng, Andy and Darrell, Trevor and Klein, Dan},
  booktitle={Proceedings of the 61st Annual Meeting of the Association for Computational Linguistics (Volume 2: Short Papers)},
  pages={747--761},
  address={Toronto, Canada},
  publisher={Association for Computational Linguistics},
  month={July},
  year={2023},
  doi={10.18653/v1/2023.acl-short.65}
}

@inproceedings{zeng2022socratic,
  title={Socratic Models: Composing Zero-Shot Multimodal Reasoning with Language},
  author={Zeng, Andy and Attarian, Maria and Ichter, Brian and Choromanski, Krzysztof and Wong, Adrian and Welker, Stefan and Tombari, Federico and Purohit, Aveek and Ryoo, Michael and Sindhwani, Vikas and Lee, Johnny and Vanhoucke, Vincent and Florence, Pete},
  booktitle={ICLR}, year={2023}
}

@article{fiedler1973connectivity,
  title={Algebraic Connectivity of Graphs}, author={Fiedler, Miroslav}, journal={Czechoslovak Mathematical Journal}, volume={23}, number={2}, pages={298--305}, year={1973}
}

@article{belkin2003laplacian,
  title={Laplacian Eigenmaps for Dimensionality Reduction and Data Representation},
  author={Belkin, Mikhail and Niyogi, Partha},
  journal={Neural Computation},
  volume={15},
  number={6},
  pages={1373--1396},
  year={2003}
}

@article{coifman2006diffusion,
  title={Diffusion Maps}, author={Coifman, Ronald R. and Lafon, Stephane}, journal={Applied and Computational Harmonic Analysis}, volume={21}, number={1}, pages={5--30}, year={2006}
}

@inproceedings{wan2024crg,
  title={Contrastive Region Guidance: Improving Grounding in Vision-Language Models without Training},
  author={Wan, David and Cho, Jaemin and Stengel-Eskin, Elias and Bansal, Mohit},
  booktitle={ECCV},
  year={2024}
}

@misc{gropl2026entropy,
  title={Entropy-Gradient Grounding: Training-Free Evidence Retrieval in Vision-Language Models},
  author={Gr{\"o}pl, Marcel and Jung, Jaewoo and Kim, Seungryong and Pollefeys, Marc and Hong, Sunghwan},
  howpublished={arXiv preprint arXiv:2604.08456},
  year={2026},
  eprint={2604.08456},
  archivePrefix={arXiv}
}

@inproceedings{wu2023scenegraphrec,
  title={Scene Graph Enhanced Pseudo-Labeling for Referring Expression Comprehension},
  author={Wu, Cantao and Cai, Yi and Li, Liuwu and Wang, Jiexin},
  booktitle={Findings of the Association for Computational Linguistics: EMNLP 2023},
  pages={11978--11990},
  year={2023}
}

@misc{an2025refspatialexpand,
  author={An, Jingkun},
  title={{RefSpatial-Expand-Bench}},
  year={2025},
  howpublished={Hugging Face dataset},
  url={https://huggingface.co/datasets/JingkunAn/RefSpatial-Expand-Bench},
  note={Revision \texttt{3b2642c}}
}

@inproceedings{zhou2025roborefer,
  author={Zhou, Enshen and An, Jingkun and Chi, Cheng and Han, Yi and Rong, Shanyu and Zhang, Chi and Wang, Pengwei and Wang, Zhongyuan and Huang, Tiejun and Sheng, Lu and Zhang, Shanghang},
  title={{RoboRefer}: Towards Spatial Referring with Reasoning in Vision-Language Models for Robotics},
  booktitle={NeurIPS},
  year={2025}
}

@misc{wu2026sgrec,
  author={Wu, Yike and B{\"o}l{\"u}c{\"u}, Necva and Wan, Stephen and Wang, Dadong and Xia, Jiahao and Zhang, Jian},
  title={Interpretable Zero-Shot Referring Expression Comprehension with Query-Driven Scene Graphs},
  howpublished={arXiv preprint arXiv:2603.25004},
  year={2026},
  eprint={2603.25004},
  archivePrefix={arXiv}
}

\clearpage
\appendix
\section*{Supplementary Material}

\paragraph{Overview.}
This supplementary material is organized into five sections. Section~A details the controller interface, validated actions, and persistent candidate state. Section~B specifies the scene-relation operators, candidate-affinity graph, and spectral representation. Section~C presents candidate verification, recovery, termination, empirical verification profiles, and the final parameter configuration. Section~D describes the perception backends, datasets, metrics, multi-metric split heatmaps, and evaluation protocol. Section~E provides split-level paired results, full-dataset error and IoU diagnostics, qualitative failure and regression analysis, ablation definitions, trace contents, and the reproduction workflow.

\section{Controller Interface and Persistent State}
\subsection{Controller configuration}
The controller is served through an OpenAI-compatible inference endpoint with frozen parameters. The final configuration is summarized in Table~\ref{tab:controller-config}. Temperature is fixed to zero, every response is validated against a typed JSON schema, and a bounded repair loop revalidates malformed responses while preserving the current state.

\begin{table}[htbp]
\caption{Controller and episode configuration for the reported evaluation.}
\label{tab:controller-config}
\centering
\small
\renewcommand{\arraystretch}{1.15}
\begin{tabular*}{0.68\linewidth}{@{\extracolsep{\fill}}ll@{}}
\toprule
Setting & Final configuration \\
\midrule
Controller & Qwen3.6-35B \\
Decoding & schema-constrained JSON \\
Temperature & 0.0 \\
Top-$p$ & 0.8 \\
Seed & 7 \\
Maximum output tokens & 512 \\
Maximum repair attempts & 4 \\
Maximum episode actions & 12 \\
Maximum detector calls & 5 \\
\bottomrule
\end{tabular*}
\end{table}

\subsection{Query plan}
The expression is compiled into
\begin{equation}
P=(y,\mathcal A^+,\mathcal A^-,\mathcal R,\rho,\nu),
\end{equation}
where $y$ is the target concept, $\mathcal A^+$ and $\mathcal A^-$ are positive and negative attributes, $\mathcal R$ is the ordered set of target--reference constraints, $\rho$ is an optional ranking or ordinal rule, and $\nu$ indicates whether rejection is admissible. The plan schema restricts categories, attributes, relations, and ordinal fields to explicit typed values. An optional short rationale is stored as non-executable metadata.

The state serialization contains the information required for the next decision: active candidate identifiers, normalized boxes, labels and aliases, accumulated evidence, named sets, relevant relation edges, a compact spectral summary, recent actions, unresolved constraints, verifier feedback, and remaining budgets. Stable identifiers are local to an episode and remain unchanged after filtering or proposal refreshes.

\subsection{Prompt templates}
The deployed prompts follow three invariant templates with fixed semantic fields and compact runtime formatting.

\paragraph{Planning template.}
\begin{quote}\small
Given a referring expression, return a structured plan containing the target category, positive and negative attributes, reference objects, typed relations, optional rank/ordinal, and rejection policy. Return the fields defined by the plan schema. The output structure consists of semantic constraints and typed operators.
\end{quote}

\paragraph{Action template.}
\begin{quote}\small
Given the plan, active candidates, named sets, relevant relation edges, spectral summary, recent history, verifier feedback, and remaining budgets, choose exactly one valid action from the action schema. Reference candidates by stable identifier; boxes, graph weights, and tool observations are supplied by the executor.
\end{quote}

\paragraph{Verification template.}
\begin{quote}\small
Given numbered candidate regions and the structured state summary, select one existing candidate or preserve the current anchor. Return a schema-valid candidate index, confidence, and a concise evidence statement. The selected index refers to an existing candidate region.
\end{quote}

\subsection{Action schema}
Table~\ref{tab:actions} lists the validated action interface. Low-level implementation aliases are normalized into these operators before execution. Every action is validated against the current state and remaining budget.

\begin{table}[t]
\caption{Schema-constrained controller actions. Numerical updates are executed outside the language model.}
\label{tab:actions}
\centering
\scriptsize
\setlength{\tabcolsep}{4pt}
\begin{tabular}{p{0.15\textwidth}p{0.39\textwidth}p{0.39\textwidth}}
\toprule
Action & Purpose and arguments & State effect \\
\midrule
Proposal & Generate or refresh target/reference proposals from a phrase list and optional parent region. & Adds observations and updates proposal memory. \\
Attribute verification & Request evidence for an unresolved attribute over a named candidate set. & Updates attribute evidence while preserving candidate identity. \\
Relation filtering & Apply a directed predicate to subject and reference sets at a fixed threshold. & Creates a named filtered set. \\
Ranking & Order a named set by area, horizontal/vertical position, or score. & Stores an ordered identifier list for ordinal selection. \\
Set operation & Apply intersection, union, or complement within a named universe. & Creates or replaces a named candidate set. \\
Crop re-detection & Acquire local evidence around an unresolved region using a phrase list. & Adds proposals while preserving existing records. \\
Backtrack & Restore the most recent valid state after an empty or invalid transition. & Reactivates a stored valid set. \\
Stop / Reject & Return the verified incumbent, or terminate when no admissible target remains. & Terminates with a box or rejection. \\
\bottomrule
\end{tabular}
\end{table}

\subsection{Candidate record}
Each proposal is normalized into a persistent candidate record
\begin{equation}
 v_i=(\mathrm{id}_i,b_i,\ell_i,\mathcal L_i,\mathcal E_i,
       \mathcal P_i,a_i,s_i),
\end{equation}
where $b_i$ is an absolute $xyxy$ box, $\ell_i$ is the canonical label, $\mathcal L_i$ contains aliases, $\mathcal E_i$ stores accumulated evidence, $\mathcal P_i$ stores source and query support, $a_i$ is the active flag, and $s_i$ is the current reasoning score. Detector outputs are clipped to the image domain before insertion.

A new proposal is merged with a compatible record when category compatibility holds and overlap exceeds $\tau_{\mathrm{merge}}=0.75$. The merge appends source evidence, aliases, and query support to the existing record. Otherwise a new stable identifier is created. Filtering updates active status while preserving inactive records for recovery and trace inspection. The active set is capped before graph construction to keep numerical cost bounded.

\subsection{Persistent state}
The complete state is
\begin{equation}
S_t=(G_t^r,G_t^a,\mathcal C_t,\mathcal M_t,H_t,B_t),
\end{equation}
where $G_t^r$ is the directed scene-relation graph, $G_t^a$ is the symmetric candidate-affinity graph, $\mathcal C_t$ is the active target set, $\mathcal M_t$ maps names to candidate sets, $H_t$ is the validated execution history, and $B_t$ contains action and tool budgets. The implementation enforces
\begin{equation}
\begin{aligned}
\mathcal C_t&\subseteq V_t, & W_t&=W_t^\top\geq0,\\
B_{t+1}&\preceq B_t, &
\operatorname{range}(\mathcal M_t)&\subseteq2^{V_t}.
\end{aligned}
\end{equation}

\section{Relation and Candidate Graphs}
\subsection{Normalized geometry}
For a box $b_i=(x_i^1,y_i^1,x_i^2,y_i^2)$, let $(c_i^x,c_i^y)$ be its center, $(w_i,h_i)$ its size, and $a_i=w_ih_i$ its area. Center displacements and edge distances are normalized by image width and height. The overlap alignment on one axis is
\begin{equation}
\operatorname{align}_x(i,j)=
\frac{|[x_i^1,x_i^2]\cap[x_j^1,x_j^2]|}
     {\min(w_i,w_j)+\epsilon},
\end{equation}
with $\operatorname{align}_y$ defined analogously.

The directional predicates combine signed center ordering with overlap on the orthogonal axis:
\begin{align}
\kappa_{\mathrm{left}}(i,j)
 &=\sigma_{\mathrm{rel}}\!\left(
 \frac{c_j^x-c_i^x}{W}-\delta_x\right)
 \operatorname{align}_y(i,j),\\
\kappa_{\mathrm{above}}(i,j)
 &=\sigma_{\mathrm{rel}}\!\left(
 \frac{c_j^y-c_i^y}{H}-\delta_y\right)
 \operatorname{align}_x(i,j),
\end{align}
where $\delta_x=\delta_y=0.02$. Right-of and below are obtained by reversing the ordered pair. Near uses normalized edge distance $d_{\mathrm{edge}}$:
\begin{equation}
\kappa_{\mathrm{near}}(i,j)
 =\exp\!\left[-\left(\frac{d_{\mathrm{edge}}(i,j)}{0.12}\right)^2\right].
\end{equation}
Overlap is box IoU. Containment scores are
\begin{equation}
\kappa_{\mathrm{inside}}(i,j)
 =\frac{|b_i\cap b_j|}{|b_i|+\epsilon},\qquad
\kappa_{\mathrm{contains}}(i,j)
 =\frac{|b_i\cap b_j|}{|b_j|+\epsilon}.
\end{equation}
The default acceptance threshold for a geometric relation is $\tau_r=0.5$. Semantic, depth-sensitive, and action relations are added with supporting observations.

\subsection{Filtering, ranking, and set algebra}
For subject set $C$, reference set $R$, and relation $r$,
\begin{equation}
F_r(C,R)=\{i\in C:\exists j\in R,
\ \kappa_r(i,j)\geq\tau_r\}.
\end{equation}
A missing reference creates an unresolved-reference signal and schedules reference proposal generation while retaining the current named set. Ranking operators sort by normalized area, $x$-center, $y$-center, or current score. Ordinals are then applied to the stored order. Negation is implemented as complement within a named parent set, which defines the candidate universe for the operation.

\subsection{Affinity construction}
The conceptual geometry, evidence, and provenance terms in the main paper are implemented through four normalized sub-kernels:
\begin{equation}
\begin{aligned}
W_{ij}&=0.30G_{ij}+0.25A_{ij}+0.35S_{ij}+0.10D_{ij},\\
W_{ii}&=0.
\end{aligned}
\label{eq:expanded-affinity}
\end{equation}
$G$ captures spatial similarity, $A$ captures category and appearance compatibility, $S$ compares accumulated candidate state including query/source support, and $D$ captures duplicate overlap. This is the expanded implementation form of the three conceptual affinity groups used in the main paper.

Let $p_i=(c_i^x/W,c_i^y/H)$ and let $\sigma_i$ be the distance from $p_i$ to its third nearest active neighbor. The self-tuning geometric kernel is
\begin{equation}
G_{ij}=\exp\!\left(
-\frac{\|p_i-p_j\|_2^2}{\sigma_i\sigma_j+\epsilon}
\right).
\end{equation}
$A_{ij}\in[0,1]$ is the clipped compatibility between canonical labels, aliases, and verified attributes. The state vector is
\begin{equation}
h_i=\left[1,\frac{q_i}{3},\frac{r_i}{5}\right]^\top,
\end{equation}
where $q_i$ counts independent query/source support and $r_i$ is the accumulated reasoning score. With $\sigma_s=0.25$,
\begin{equation}
S_{ij}=\exp\!\left(-\frac{\|h_i-h_j\|_2^2}{2\sigma_s^2}\right),
\qquad
D_{ij}=\operatorname{IoU}(b_i,b_j)A_{ij}.
\end{equation}
All terms are clipped to $[0,1]$ before combination.

\subsection{Sparsification}
The dense affinity is reduced to a union-$k$NN graph with $k=5$. An edge is retained when either endpoint selects the other among its five largest off-diagonal affinities. Retained weights are symmetrized by averaging the two directed values. Edges below $0.05$ are pruned, and the diagonal is reset to zero. The graph is rebuilt after every change to the active candidate set.

\subsection{Normalized Laplacian}
Let $D_{ii}=\sum_jW_{ij}$ and set $D_{ii}^{-1/2}=0$ for zero-degree nodes. We use
\begin{equation}
L_{\mathrm{sym}}=D^{-1/2}(D-W)D^{-1/2},
\qquad L_{\mathrm{sym}} u_k=\lambda_ku_k.
\end{equation}
This form agrees with $I-D^{-1/2}WD^{-1/2}$ on positive-degree nodes and assigns zero rows and columns to isolated nodes. Dense symmetric eigendecomposition is used because the active candidate set is capped at 40. Eigenvalues are sorted in ascending order and clipped to the numerical interval $[0,2]$.

Let
\begin{equation}
q_t=|\{k:\lambda_k\leq10^{-6}\}|
\end{equation}
be the numerical nullity. We initially retain
\begin{equation}
\bar r_t=\min\{4,n_t-q_t\}
\end{equation}
positive-frequency modes. If the boundary intersects a repeated eigenvalue, $r_t$ is extended to contain the complete tied eigenspace; otherwise $r_t=\bar r_t$. The candidate embedding is
\begin{equation}
U_t=[u_{q_t+1},\ldots,u_{q_t+r_t}],
\qquad z_i=U_t^\top e_i.
\end{equation}
Pairwise distances are invariant to eigenvector signs and to orthogonal rotations within a retained tied eigenspace. For a single active candidate, the embedding is empty and both the semantic margin and nearest-competitor spectral distance are set to $+\infty$. An empty active set bypasses spectral computation and triggers recovery or rejection.

\subsection{Serialized spectral summary}
The controller receives a compact spectral summary containing leading positive eigenvalues, selected eigengaps, graph density, numerical component count, and distances between the leading candidate and its closest spectral competitors. The verifier uses these values jointly with semantic evidence; relation predicates continue to be evaluated by the directed relation graph.

\section{Verification and Final Configuration}
\subsection{Candidate support}
The verifier combines detector support, accumulated positive and negative evidence, operator priors, and conflict penalties. In compact notation,
\begin{equation}
s_i^t=\beta_0p_i+
\sum_{r\in\mathcal Q^+}\beta_re_{i,r}^t-
\sum_{r\in\mathcal Q^-}\beta_re_{i,r}^t-\Omega_i^t,
\end{equation}
where $\mathcal Q^+$ and $\mathcal Q^-$ are the positive and negative query constraints. For backends with comparable calibrated scores, the detector prior is active; otherwise $\beta_0=0$. The implementation also provides a geometric operator prior for left/right, top/bottom, center, large/small, and ordinal cues. The geometric operator prior contributes to candidate support together with detector and accumulated evidence.

Let $i_t^*$ be the incumbent. For $|\mathcal C_t|\geq2$,
\begin{equation}
m_t=s_{(1)}^t-s_{(2)}^t,
\qquad
d_t^{\mathrm{spec}}=
\min_{j\ne i_t^*}\|z_{i_t^*}-z_j\|_2.
\end{equation}
For $|\mathcal C_t|=1$, $m_t=d_t^{\mathrm{spec}}=+\infty$. Following Section~3.5 of the main paper, a verified stop requires satisfaction of all hard constraints, $m_t\geq\tau_{\mathrm{sem}}$, $d_t^{\mathrm{spec}}\geq\tau_z$, and $\eta_t=0$. In the deployed system, these separation checks are operationalized through the default ambiguity margin (0.12) and anchor-risk gate (1.2), which decide whether the bootstrap state can terminate directly or enters full controller verification.

\subsection{Evidence-Guided Candidate Switching}
\begin{figure}[!htbp]
\centering
\includegraphics[width=\textwidth]{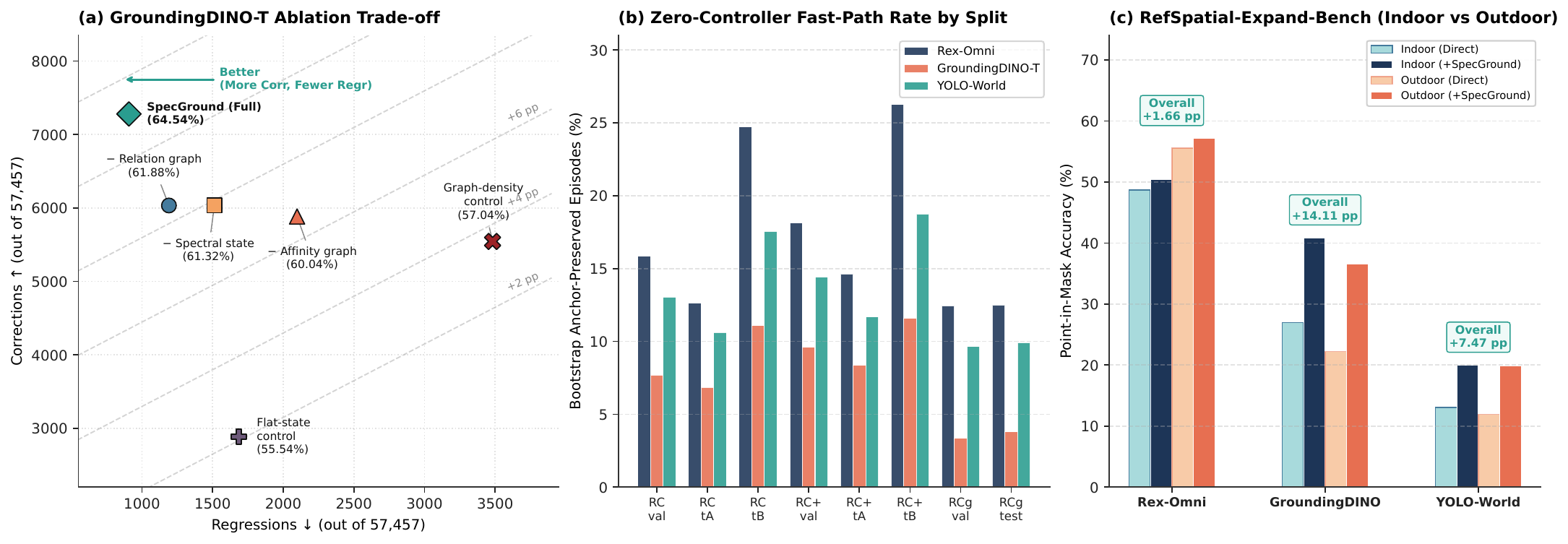}
\caption{Verification and system profiles: (a) GroundingDINO-T ablation and control trade-off between corrections and regressions with iso-$\Delta$Acc contours, (b) share of episodes resolved via the zero-controller bootstrap fast path across splits, and (c) RefSpatial-Expand-Bench Point-in-Mask accuracy by indoor and outdoor scenes.}
\label{fig:supp-ablation-profile}
\end{figure}

The direct-backend prediction initializes the anchor. Consistent with the replacement rule in Section~3.5 of the main paper ($s_j^t-s_{i_t^*}^t\geq\tau_a$ with non-decreasing hard-constraint satisfaction), candidate switching is guarded by the verifier's switch-confidence threshold (0.68), with pairwise confirmation available for close anchor--challenger comparisons. Geometric operator-prior overrides apply threshold 0.60, with independent source support weighted by 0.35. Figure~\ref{fig:supp-ablation-profile} summarizes the empirical impact of these verification rules: the full dual-graph and spectral state achieves the strongest correction--regression Pareto trade-off on GroundingDINO-T, allows up to 26.2\% of Rex-Omni episodes and 18.7\% of YOLO-World episodes to terminate via the zero-controller bootstrap fast path, and transfers consistently across indoor and outdoor scenes on RefSpatial-Expand-Bench.

\subsection{Recovery}
Verification feedback is mapped to a specific next observation:
\begin{itemize}
\item unresolved category or reference $\rightarrow$ proposal generation;
\item unresolved attribute $\rightarrow$ attribute verification;
\item uncertain localization $\rightarrow$ crop re-detection;
\item unresolved relation $\rightarrow$ reference detection followed by relation filtering;
\item empty active set $\rightarrow$ restoration of the last valid named set;
\item exhausted budget $\rightarrow$ best verified active state or rejection.
\end{itemize}
Every recovery action preserves the previous candidate records and appends a trace event.

\subsection{Final Hyperparameters}
Table~\ref{tab:hyperparameters} lists the shared run settings and maps the verification thresholds from Section~3.5 to their deployed configuration values. Backend-specific thresholds appear separately in Table~\ref{tab:backends}. The launch configurations and machine-readable manifests record the run settings for reproduction.

\begin{table}[t]
\caption{Shared non-backend hyperparameters and deployed verification thresholds corresponding to Section~3.5.}
\label{tab:hyperparameters}
\centering
\scriptsize
\setlength{\tabcolsep}{4pt}
\begin{tabular}{p{0.20\textwidth}>{\raggedright\arraybackslash}p{0.19\textwidth}p{0.15\textwidth}p{0.38\textwidth}}
\toprule
Component & Parameter & Value & Role \\
\midrule
Proposal memory & merge IoU & 0.75 & Merge compatible observations into a stable record. \\
Proposal memory & persistent capacity & 100 & Cap the persistent pool of candidate records. \\
Episode & maximum actions & 12 & Set the controller--executor interaction horizon. \\
Episode & maximum detector calls & 5 & Set the additional-perception budget. \\
Verifier & maximum displayed candidates & 8 & Set the verifier candidate capacity. \\
Verifier & ambiguity margin ($\tau_{\mathrm{sem}}, \tau_z$) & 0.12 & Default separation margin for ambiguity detection (with risk gate 1.2). \\
Verifier & minimum switch confidence ($\tau_a$) & 0.68 & Verifier confidence gate operationalizing anchor replacement. \\
Verifier & operator override & 0.60 & Threshold on the geometric operator prior for an override. \\
Verifier & source-support weight & 0.35 & Weight independent proposal support. \\
Verifier display & maximum image side & 900 px & Set the candidate-visualization scale. \\
Verifier display & crop-cell size & 172 px & Candidate crop resolution. \\
Relation graph & horizontal/vertical margin & 0.02 & Suppress negligible directional offsets. \\
Relation graph & near scale & 0.12 & Normalize edge-distance decay. \\
Relation graph & default relation threshold & 0.50 & Accept a geometric relation. \\
Affinity graph & active candidate cap & 40 & Cap $n_t$ for affinity construction and spectral decomposition. \\
Affinity graph & graph $k$ & 5 & Union-$k$NN sparsification. \\
Affinity graph & local scale neighbors & 3 & Self-tuning geometric bandwidth. \\
Affinity graph & minimum edge weight & 0.05 & Set the affinity sparsification threshold. \\
Affinity graph & $G/A/S/D$ weights & 0.30/0.25/0.35/0.10 & Combine geometry, appearance, state, and duplicate support. \\
Affinity graph & state bandwidth $\sigma_s$ & 0.25 & State-similarity RBF scale. \\
Spectral state & numerical zero $\epsilon_0$ & $10^{-6}$ & Identify the numerical nullspace. \\
Spectral state & retained positive modes & up to 4 & Compact candidate embedding. \\
Trace display & maximum relation edges & 24 & Set the serialized relation-edge capacity. \\
\bottomrule
\end{tabular}
\end{table}

\section{Backends and Evaluation Protocol}
\subsection{Perception Backends}
All perception models operate in frozen inference mode. Bounding boxes are converted to a common absolute $xyxy$ convention and clipped to the image domain. Table~\ref{tab:backends} gives the final evaluation settings.

\begin{table}[t]
\caption{Perception backend settings. All reported paired comparisons use the same checkpoint and preprocessing within each backend.}
\label{tab:backends}
\centering
\scriptsize
\setlength{\tabcolsep}{4pt}
\begin{tabular}{p{0.15\textwidth}p{0.23\textwidth}p{0.20\textwidth}p{0.34\textwidth}}
\toprule
Backend & Model/checkpoint & Thresholds & Output handling \\
\midrule
Rex-Omni & Official Rex-Omni detection checkpoint & temperature 0, top-$p$ 0.05, top-$k$ 1; max 2048 tokens & Query phrase detections are parsed into label, optional score, and absolute $xyxy$ boxes. \\
GroundingDINO-T & Official Swin-T OGC checkpoint & box 0.25, text 0.20, max 100 detections & Highest-scoring direct prediction is used for the baseline; the proposal list is retained for SpecGround. \\
YOLO-World & Official v2-S open-vocabulary checkpoint & confidence 0.05, NMS IoU 0.70, max 100 detections & Query-derived class texts are supplied to the detector and normalized to the shared candidate format. \\
\bottomrule
\end{tabular}
\end{table}

\subsection{Datasets and split sizes}
The loader reads sentence-level referring expressions and converts ground-truth boxes from $xywh$ to absolute $xyxy$. The final evaluation contains the splits in Table~\ref{tab:splits}; their sum is 57,457 expressions.

\begin{table}[t]
\caption{Evaluation split sizes. RefCOCO and RefCOCO+ use the UNC split; RefCOCOg uses the UMD split.}
\label{tab:splits}
\centering
\small
\renewcommand{\arraystretch}{1.12}
\begin{tabular*}{0.63\linewidth}{@{\extracolsep{\fill}}llr@{}}
\toprule
Dataset & Split & Expressions \\
\midrule
RefCOCO & val & 10,834 \\
RefCOCO & testA & 5,657 \\
RefCOCO & testB & 5,095 \\
RefCOCO+ & val & 10,758 \\
RefCOCO+ & testA & 5,726 \\
RefCOCO+ & testB & 4,889 \\
RefCOCOg & val & 4,896 \\
RefCOCOg & test & 9,602 \\
\midrule
Total & & 57,457 \\
\bottomrule
\end{tabular*}
\end{table}

\subsection{Metrics}
For prediction $\hat b_i$ and ground-truth box $b_i^*$,
\begin{equation}
\operatorname{IoU}_i=
\frac{|\hat b_i\cap b_i^*|}{|\hat b_i\cup b_i^*|}.
\end{equation}
Top-1 accuracy and mean IoU are
\begin{align}
Acc@0.5&=\frac1N\sum_{i=1}^N
\mathbf{1}[\operatorname{IoU}_i\geq0.5],\\
\operatorname{mIoU}&=\frac1N\sum_{i=1}^N\operatorname{IoU}_i.
\end{align}
Proposal Recall@0.5 is
\begin{equation}
\operatorname{Recall@0.5}=
\frac1N\sum_{i=1}^N
\mathbf{1}\left[\max_{b\in\mathcal B_i}
\operatorname{IoU}(b,b_i^*)\geq0.5\right].
\end{equation}
Controller and detector calls are counted directly from each episode trace. Weighted overall metrics use split sample counts. The Avg. column in the main paper is the unweighted mean of the eight split accuracies.

For paired analysis, corrected, regressed, unchanged-correct, and unchanged-wrong cases are defined per expression. The accounting identity is
\begin{equation}
\Delta\operatorname{Acc}
=\frac{N_{\mathrm{corr}}-N_{\mathrm{regr}}}{N}\times100.
\end{equation}
Changed-prediction precision, correction coverage, and regression risk are
\begin{align}
P_{\mathrm{change}}
 &=\frac{N_{\mathrm{corr}}}
 {N_{\mathrm{corr}}+N_{\mathrm{regr}}},\\
C_{\mathrm{err}}
 &=\frac{N_{\mathrm{corr}}}{N_{\mathrm{base\ wrong}}},\\
R_{\mathrm{corr}}
 &=\frac{N_{\mathrm{regr}}}{N_{\mathrm{base\ correct}}}.
\end{align}

\subsection{Run protocol}
\begin{figure}[!htbp]
\centering
\includegraphics[width=0.96\textwidth]{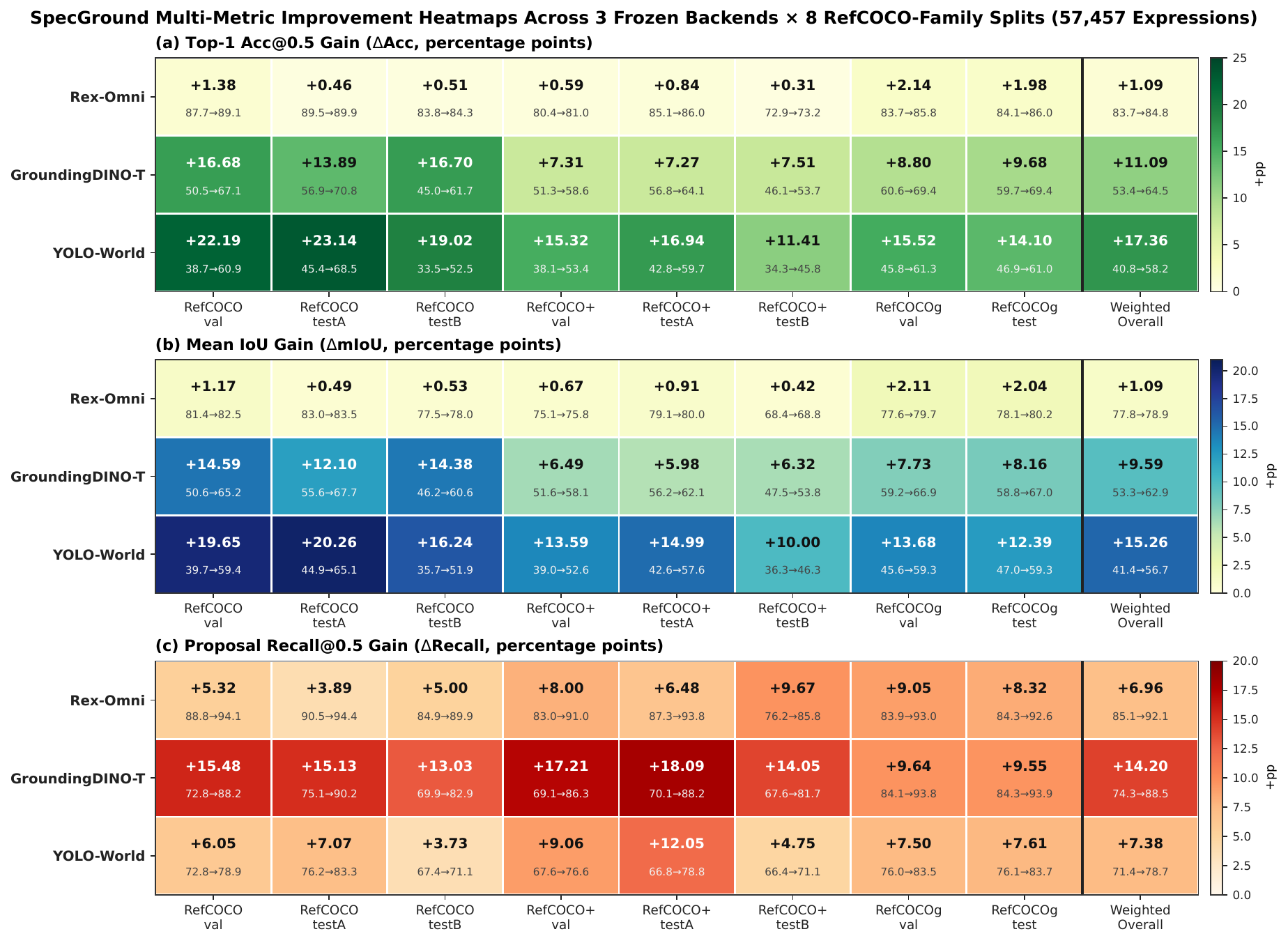}
\caption{Multi-metric improvement heatmaps across all three frozen backends and eight RefCOCO-family splits (plus the sample-weighted overall mean). Each cell displays the net gain in percentage points alongside the direct-baseline and SpecGround scores.}
\label{fig:supp-heatmaps}
\end{figure}

Each final configuration is evaluated once over every expression in each split under fixed decoding settings. Direct and paired runs use the same backend checkpoint, image preprocessing, split order, and coordinate conversion. All model parameters remain frozen, and RefCOCO-family data are used exclusively for evaluation. Component ablations reuse the same GroundingDINO-T evaluation population and differ only in the removed state component. Figure~\ref{fig:supp-heatmaps} summarizes the resulting per-split improvements across all three core metrics ($\Delta\mathrm{Acc@0.5}$, $\Delta\mathrm{mIoU}$, and $\Delta\mathrm{Recall@0.5}$) and every backend--split cell; every entry is strictly positive, highlighting Rex-Omni's proposal-recall expansion (+6.96 points overall) alongside GroundingDINO-T and YOLO-World's double-digit accuracy and mIoU gains.

\section{Additional Results and Reproduction}
\subsection{Split-wise paired outcomes}
Table~\ref{tab:split-paired} expands the paired accounting in the main paper. Each cell reports corrections, regressions, and the resulting accuracy change in percentage points. Corrections exceed regressions on every split for all three backends.

\begin{table}[!htbp]
\caption{Split-wise paired outcomes. $\Delta$Acc is the exact change induced by corrections minus regressions.}
\label{tab:split-paired}
\centering
\footnotesize
\renewcommand{\arraystretch}{1.04}
\begin{tabular*}{0.76\linewidth}{@{\extracolsep{\fill}}lrrr@{}}
\toprule
Split & Corr. & Regr. & $\Delta$Acc \\
\midrule
\multicolumn{4}{l}{\textit{Rex-Omni}} \\
RefCOCO val & 183 & 33 & +1.38 \\
RefCOCO testA & 69 & 43 & +0.46 \\
RefCOCO testB & 74 & 48 & +0.51 \\
RefCOCO+ val & 230 & 166 & +0.59 \\
RefCOCO+ testA & 125 & 77 & +0.84 \\
RefCOCO+ testB & 121 & 106 & +0.31 \\
RefCOCOg val & 149 & 44 & +2.14 \\
RefCOCOg test & 298 & 108 & +1.98 \\
\midrule
\multicolumn{4}{l}{\textit{GroundingDINO-T}} \\
RefCOCO val & 1,893 & 86 & +16.68 \\
RefCOCO testA & 831 & 45 & +13.89 \\
RefCOCO testB & 918 & 67 & +16.70 \\
RefCOCO+ val & 986 & 200 & +7.31 \\
RefCOCO+ testA & 475 & 59 & +7.27 \\
RefCOCO+ testB & 483 & 116 & +7.51 \\
RefCOCOg val & 551 & 120 & +8.80 \\
RefCOCOg test & 1,144 & 215 & +9.68 \\
\midrule
\multicolumn{4}{l}{\textit{YOLO-World}} \\
RefCOCO val & 2,534 & 130 & +22.19 \\
RefCOCO testA & 1,370 & 61 & +23.14 \\
RefCOCO testB & 1,023 & 54 & +19.02 \\
RefCOCO+ val & 1,853 & 205 & +15.32 \\
RefCOCO+ testA & 1,061 & 91 & +16.94 \\
RefCOCO+ testB & 655 & 97 & +11.41 \\
RefCOCOg val & 843 & 83 & +15.52 \\
RefCOCOg test & 1,576 & 222 & +14.10 \\
\bottomrule
\end{tabular*}
\end{table}

\begin{figure}[!htbp]
\centering
\includegraphics[width=0.98\textwidth]{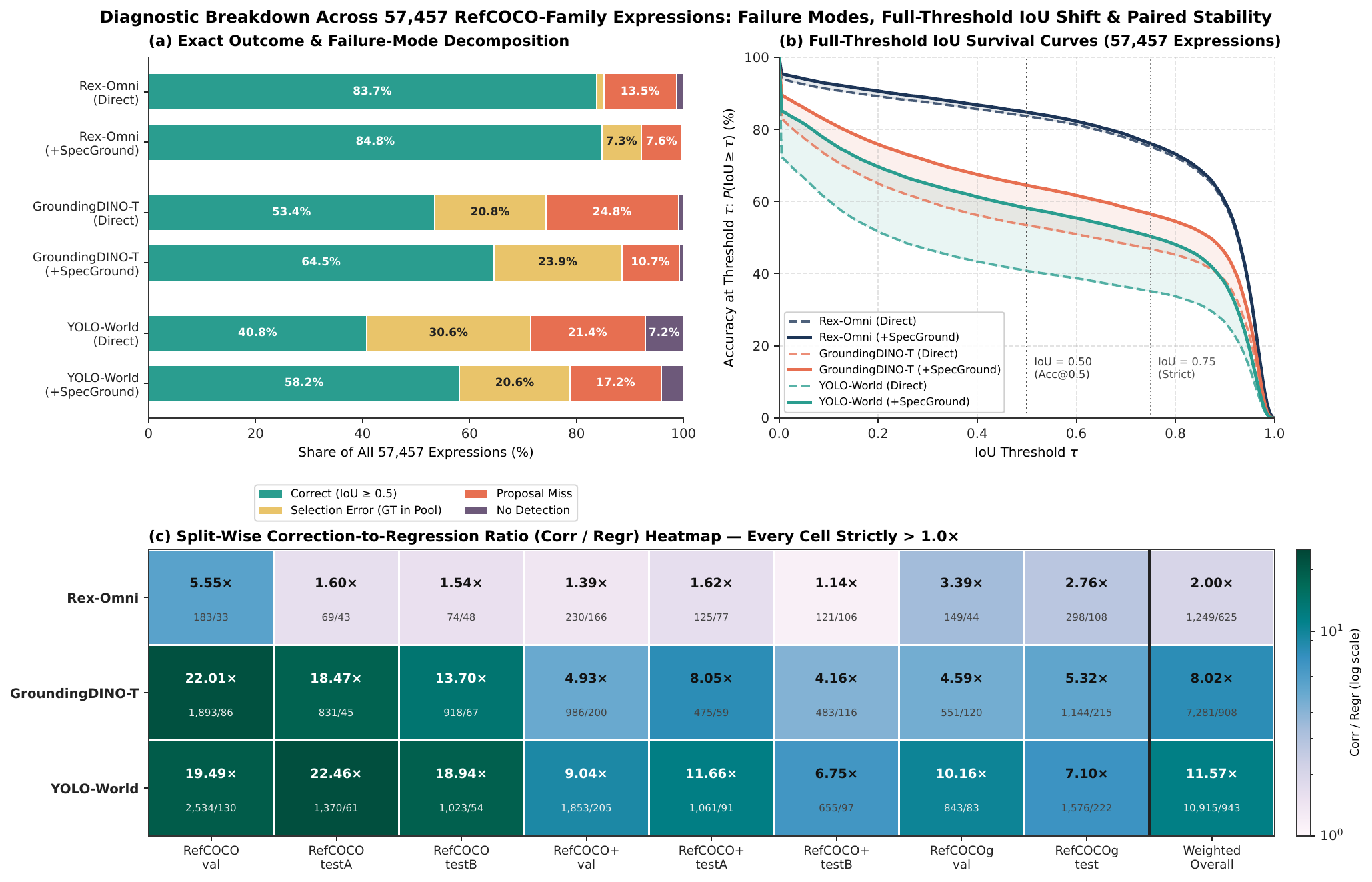}
\caption{Full-dataset diagnostic analysis on all 57,457 RefCOCO-family expressions: (a) exact outcome and failure-mode decomposition, (b) full-threshold IoU survival curves $P(\mathrm{IoU}\geq\tau)$, and (c) split-wise correction-to-regression ratios on a logarithmic color scale.}
\label{fig:supp-diagnostics}
\end{figure}

Figure~\ref{fig:supp-diagnostics} extends this paired accounting across all 57,457 expressions. SpecGround reduces proposal misses on every backend and narrows YOLO-World's selection-error share from 30.56\% to 20.58\%. Full-threshold survival curves $P(\mathrm{IoU}\geq\tau)$ confirm consistent gains over direct detection across the entire IoU spectrum, including stricter localization thresholds such as $\tau=0.75$. Moreover, the split-wise correction-to-regression ratio remains strictly above $1.0\times$ in all 24 cells, reaching up to $22.01\times$ on GroundingDINO-T and $22.46\times$ on YOLO-World.

\subsection{Qualitative Failure and Regression Analysis}
\begin{figure}[!htbp]
\centering
\includegraphics[width=0.96\textwidth]{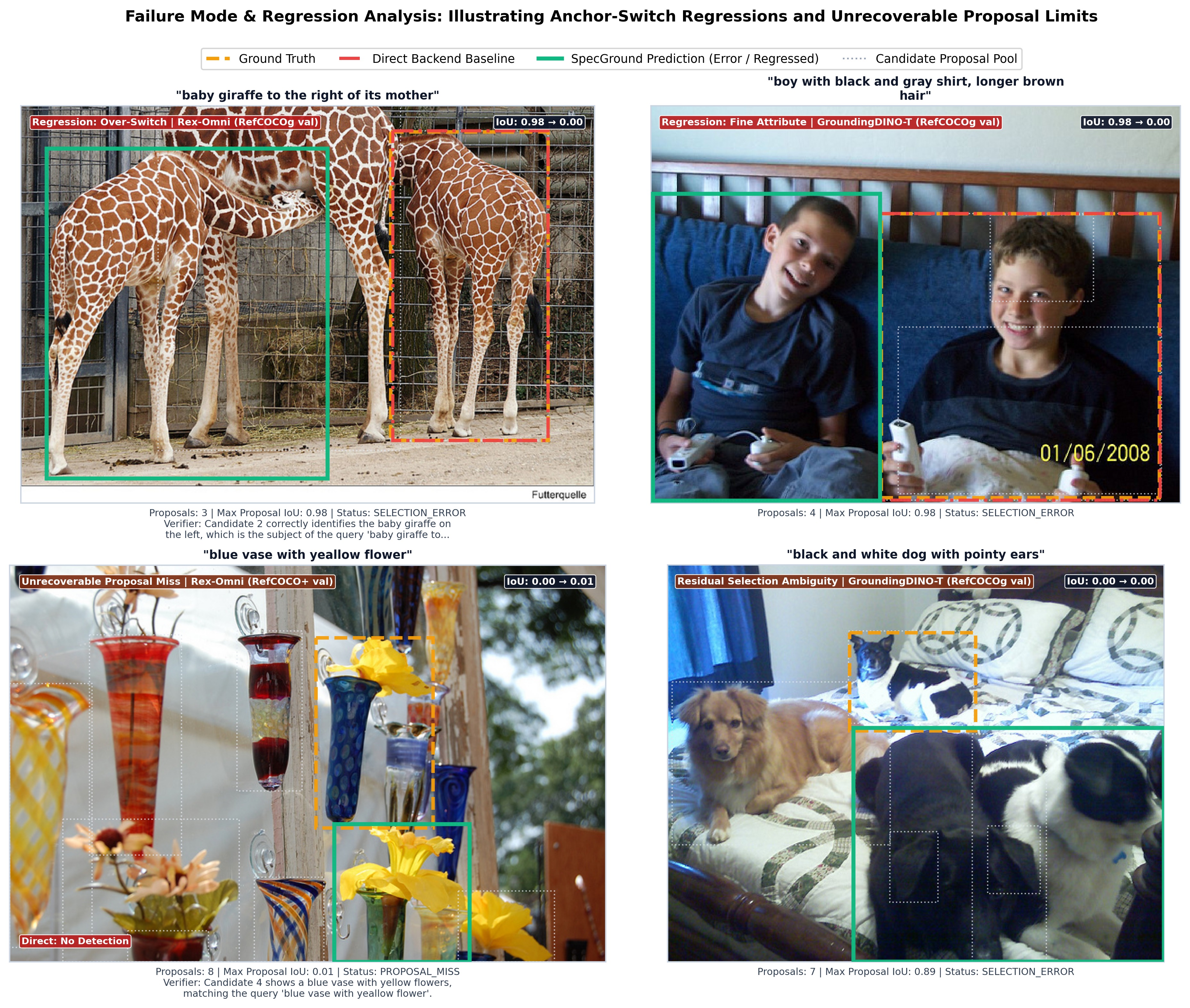}
\caption{Representative regression and failure cases on RefCOCO+ and RefCOCOg. Top: anchor-switch regressions where a correct direct prediction (red) is replaced by an incorrect distractor (green). Bottom: an unrecoverable proposal miss (left, no proposal overlaps the ground-truth box) and a residual selection error among visually similar candidates (right).}
\label{fig:supp-failures}
\end{figure}

To complement the positive examples in the main paper, Figure~\ref{fig:supp-failures} shows four representative failure and regression cases. The top row illustrates anchor-switch regressions where the direct prediction already matched the ground truth (IoU~0.98), yet the verifier switched to a competing same-category instance due to relational perspective or fine-grained attribute ambiguity. The bottom row illustrates the two primary unrecoverable error modes noted in the Limitations section: targets absent from every detector proposal (maximum proposal IoU~0.01) and residual selection ambiguity among visually similar cluttered instances.

\subsection{Ablation and Trace Protocol}
The relation ablation disables typed scene edges and relation filtering while preserving proposal memory and the candidate list. The affinity ablation removes $W$ and all dependent spectral quantities. The spectral ablation retains the affinity graph but removes eigenvalues, eigengaps, and embedding distances from verifier input. All variants use the same GroundingDINO-T population, controller configuration, candidate budget, and evaluation metrics.

Each episode record contains the query plan, candidate records, named sets, relevant relation edges, affinity statistics, spectral summary, validated actions, perception observations, call counters, verifier output, and termination reason. The same records generate prediction files, correction/regression accounting, and aggregate tables. Trace artifacts use repository-relative identifiers.

\clearpage
\subsection{Reproduction Package}
The reproduction package is organized around four commands: direct-backend evaluation, SpecGround evaluation, paired comparison, and matrix aggregation. It includes the RefCOCO-family loader, shared geometry conversion, backend adapters, graph and spectral operators, controller schemas, evaluation metrics, ablation flags, and result summarization scripts. Environment and launch manifests record the controller endpoint, detector checkpoint, thresholds, decoding settings, and output directories for each run.

A complete reproduction follows this order:
\begin{enumerate}
\item prepare the standard RefCOCO, RefCOCO+, and RefCOCOg annotations and COCO images;
\item run each direct backend on the requested split;
\item run SpecGround with the corresponding direct predictions and proposal source;
\item compute per-expression IoU and paired outcome labels;
\item aggregate split results with sample-count weighting;
\item generate the correction/regression tables and call-count summaries.
\end{enumerate}
A single final configuration is applied to all eight splits.

\end{document}